\documentclass{article}

 \usepackage{icwm}
\usepackage{amsmath,amsfonts,bm}

\def\eqref#1{equation~\ref{#1}}
\def\1{\bm{1}}

\def\va{{\bm{a}}}
\def\vb{{\bm{b}}}

\def\vg{{\bm{g}}}
\def\vh{{\bm{h}}}

\def\vp{{\bm{p}}}

\def\vu{{\bm{u}}}
\def\vv{{\bm{v}}}

\def\vx{{\bm{x}}}

\def\vz{{\bm{z}}}

\DeclareMathAlphabet{\mathsfit}{\encodingdefault}{\sfdefault}{m}{sl}
\SetMathAlphabet{\mathsfit}{bold}{\encodingdefault}{\sfdefault}{bx}{n}

\usepackage[utf8]{inputenc} % allow utf-8 input
\usepackage[T1]{fontenc}    % use 8-bit T1 fonts

\author{Stefano Ferraro$^{1,2}$, Akihiro Nakano$^{2}$, Tal Daniel$^{3}$, Masahiro Suzuki$^{2}$, \& Yutaka Matsuo$^{2}$ \\
$^{1}$Ghent University \quad $^{2}$The University of Tokyo \quad $^{3}$Carnegie Mellon University \\
\texttt{stefano.ferraro@ugent.be}
}

\usepackage{newfloat}
\usepackage{amsfonts}
\usepackage{amssymb}  % \checkmark in the positioning table (Appendix A)
\usepackage{bm}
\usepackage{amsmath}
\usepackage{mathtools} % for \mathclap, used to stop wide underbrace labels from adding spacing
\usepackage{listings}
\usepackage{multirow}
\usepackage{makecell}
\usepackage{graphicx}
\usepackage{subcaption}
\usepackage{algorithm}
\usepackage{algorithmic}

\usepackage{booktabs}
\usepackage{float}   % provides the [H] float placement used throughout

\newcommand{\OurMethod}{COMB}
\providecommand{\vx}{\bm{x}}
\providecommand{\vz}{\bm{z}}
\providecommand{\va}{\bm{a}}

\providecommand{\vh}{\bm{h}}
\providecommand{\vg}{\bm{g}}
\providecommand{\vp}{\bm{p}}

\usepackage{tcolorbox}
\tcbuselibrary{breakable}  % required by the [breakable] option on the predictions box
\usepackage{enumitem}
\usepackage{amsthm}

\newtheorem{proposition}{Proposition}

\newcommand{\dose}{\eta}

\title{\OurMethod{}: A Factorized Object-Centric World Model, and What Its Structure Buys a Policy}

\begin{document}

\maketitle

\begin{abstract}
Object-centric world models decompose scenes into entities, but each entity is typically represented by a single unstructured embedding. We study whether policy learning also benefits from a second decomposition, in which each entity is represented by named attributes such as position and appearance. This factorization can, in principle, support transfer to attribute combinations that were never observed during training. We introduce \OurMethod{}, an object-centric world model with explicitly factorized per-entity latents, learned without attribute supervision and trained for online model-based RL in imagination. It achieves the highest or tied-highest return on eight 2D and 3D manipulation tasks and leads the baselines on held-out attribute combinations. To separate representation format from information content, we freeze \OurMethod{} and insert an invertible map between its representation and the policy heads. The map preserves all information, changes only the coordinates in which it is expressed, and can be varied continuously. On 2D and 3D tasks with held-out position--colour combinations, entangling the attributes reduces return by $31$--$37\%$ at a fixed budget, with larger losses at higher doses, and reduces held-out return by up to $30\%$ at matched in-distribution skill. Linear scrambling produces no resolvable loss. These results suggest that, once entities are separated, policy learning benefits from making task-relevant attributes linearly readable; the effect therefore depends on both the representation and the head that reads it.
\end{abstract}


\section{Introduction}

World models learn environment dynamics from experience and use the learned model to train an agent in imagination~\citep{ha2018wm,hafner2023dreamer3}. Object-centric world models (OCWMs) go a step further by representing a scene as a set of entities~\citep{greff2020binding}. This structure has been linked to better compositional generalization and data efficiency: object-centric representations can support robust property prediction, be less sensitive to some out-of-distribution (OOD) shifts~\citep{dittadi2022generalization}, and generalize compositionally better than dense representations when data or compute are limited~\citep{kapl2025object}.

It is much less clear whether these benefits translate to policy learning. Object-centric agents have reported gains on relational manipulation and visually complex scenes~\citep{mosbach2025sold,haramati2024ecrl,zhang2025ocstorm}, but a systematic study of object-centric pre-training for RL found improvements mainly on relational-reasoning tasks, with similar or worse performance elsewhere and no consistent advantage out of distribution~\citep{yoon2023investigation}. Likewise, a world model with disentangled object-level latents can reconstruct and predict well while training weaker policies than DreamerV3~\citep{ferraro2025when}; under distribution shift, a scene-centric world model using similar pretrained features can remain competitive with object-centric alternatives~\citep{nazirjonov2026better}. These comparisons change several ingredients at once, including the encoder, the information it retains, the head that reads the representation, and the coordinates in which that information is expressed. As a result, they do not isolate which property of an object-centric representation, if any, benefits a policy.

We isolate one such property. An OCWM separates a scene into entities, but each entity is still usually an unstructured embedding. We instead consider a second decomposition in which each entity is written as a sum of per-attribute codes, such as position and appearance. This structure should help a policy because, with an additive code, a policy that has seen a red object on the left, a red one on the right, and a blue one on the right can already read the corresponding blue-left state (Section~\ref{sec:theory}), without observing every combination. This is a claim about representation \emph{format}, not \emph{content}: an invertible map applied after a frozen encoder changes the coordinates while preserving all information, so format can be tested with content held fixed. Our contributions are:
\begin{itemize}[leftmargin=1.2em,itemsep=1pt,topsep=2pt]
    \item \textbf{\OurMethod{}}, an object-centric world model whose per-entity latents are factorized
          into position, scale, depth, and appearance without attribute supervision, trained for online
          model-based RL in imagination and evaluated against holistic and slot-based world models on eight
          2D and 3D tasks (Sections~\ref{sec:method}--\ref{sec:exp_policy_learning}).
    \item \textbf{Generalization Arena}, a manipulation benchmark built around held-out attribute
          combinations, distractors, and relational variants (Section~\ref{sec:exp_policy_learning}).
    \item \textbf{Entanglement dosing}, an intervention that scrambles a frozen representation by a
          controlled amount while preserving its information exactly. With a calibrated placebo and
          conditioning-matched linear controls, it turns the usual binary ablation into a dose--response
          experiment (Sections~\ref{sec:dial}--\ref{sec:exp_dose}).
\end{itemize}

\section{Related Work}
\label{sec:related}

\paragraph{World models and object-centric world models.} Latent world models learn dynamics from pixels and train behaviour in imagination or by planning. The Dreamer family~\citep{hafner2019planet,hafner2020dreamer2,hafner2023dreamer3} and TD-MPC2~\citep{hansen2024tdmpc2} are strong baselines for sample-efficient online control, alongside transformer-based and large-scale video world models~\citep{micheli2023transformers,zhang2023storm,bruce2024genie,hafner2025dreamer4}. Their state is a single holistic vector with no explicit entity or attribute boundaries, so transfer across object configurations must be learned by the downstream heads. Object-centric world models instead represent a scene as a set of slot embeddings~\citep{burgess2019monet,greff2019multi,locatello2020object}, extended to video~\citep{kipf2022conditional,wu2023slotformer} and to real-world scenes through pretrained features~\citep{seitzer2023bridging,zadaianchuk2023object}, and supporting relational prediction and planning~\citep{veerapaneni2019op3,kossen2020structured}. Recent work reports gains in online RL on relational and visually complex tasks~\citep{ferraro2023focus,mosbach2025sold,zhang2025ocstorm,nishimoto2025stica,feng2025fiocwm}. Each slot, however, is still an unstructured embedding: the scene is decomposed into entities, not into attributes.

\paragraph{Factorized particle representations.} Another line of work represents each entity with explicit attributes. SCALOR and G-SWM separate an object's location from its appearance~\citep{jiang2020scalor,lin2020improving}, while Deep Latent Particles~\citep{daniel2022dlp,daniel2024ddlp} use particles with named position, scale, depth, transparency, and appearance coordinates. These representations have been used for model-free goal-conditioned RL~\citep{zadaianchuk2021smorl,haramati2024ecrl}, diffusion policies learned from demonstrations~\citep{qi2025ecdiffuser}, and LPWM~\citep{daniel2026lpwm}, a particle world model trained end-to-end on video with per-particle latent actions and conditioning on actions, language, or goal images. LPWM is the closest model to ours and uses the same 2D particle, but it learns no reward, value, or policy from interaction, and ECRL learns no world model; \OurMethod{} does both, training reward, critic, and actor online in imagination. This online setting is central to our question because policy training determines which attribute combinations are actually visited. Appendix~\ref{app:related} compares these models property by property (Table~\ref{tab:particle_taxonomy}).

\section{Why Should Structure Help a Policy?}
\label{sec:theory}

A policy can only learn from states it encounters. Its reward head, critic, and actor are fitted on the states visited during training and then applied to states that may be new. The relevant question is therefore how well what the heads learn on visited states transfers to states they have not seen. Even a simple example shows that this depends on how the representation is written.

\paragraph{A toy example.} Consider an object with a \emph{position} attribute $p$ (left or right) and an \emph{appearance} attribute $f$ (red or blue). Suppose training has seen a red object on the left, a red one on the right, and a blue one on the right, but never a blue one on the left. A \emph{factorized} representation writes the object as one code per attribute, added together,
\begin{equation}
z(p,f) \;=\; e_p + c_f .
\label{eq:factorized}
\end{equation}
With this code, the unseen combination is determined by the three seen ones,
\begin{equation}
z(\text{left},\text{blue}) \;=\; z(\text{left},\text{red}) + z(\text{right},\text{blue}) - z(\text{right},\text{red}),
\label{eq:parallelogram}
\end{equation}
and any linear readout $w^\top z$ satisfies the same identity. Two linear readouts that agree on the three seen combinations must therefore agree on the fourth: the learned mapping extends to blue-left even though that combination was never observed. More generally, with $P$ position values and $F$ appearance values, $P{+}F{-}1$ well-chosen combinations determine all $P{\times}F$ combinations. When two attributes share one part of the factorized representation, as shape and colour do in \OurMethod{}'s appearance code, there is no equivalent shortcut. Still, the effect of an unseen appearance is localized to that code: if the new code differs by $\epsilon$, a linear readout changes by $w^\top\epsilon$ and nothing else. An entangled code provides no analogous bound.

% The shortcut depends on writing the representation as a sum of per-attribute parts. We first build a world model with this structure (Section~\ref{sec:method}) and evaluate it as a complete system (Section~\ref{sec:exp_policy_learning}). We then return to the same setting in Section~\ref{sec:dial} and ask what happens when the factorized code is scrambled.

\section{\OurMethod{}}
\label{sec:method}

We build on Dynamic Deep Latent Particles (DDLP)~\citep{daniel2022dlp,daniel2024ddlp}, a VAE-based
method for unsupervised object-centric representation learning that decomposes an observation
$\vx_t$ into $K$ low-dimensional latent ``particles'' $\{\vz_t^k\}_{k=1}^{K}$ ($k{=}0$ is a learned
background slot), evolved by a dynamics predictor and rendered back to pixels by a decoder
(Appendix~\ref{app:ddlp}). What matters here is how a particle is \emph{written}:
\begin{equation}
\vz^k_t \;=\; \big(\,\underbrace{\vz^k_{p,t}}_{\mathclap{{\small\text{position}}}},\ \vz^k_{d,t},\ \vz^k_{s,t},\ \vz^k_{v,t},\ \underbrace{\vz^k_{f,t}}_{\mathclap{{\small\text{appearance}}}}\,\big),
\quad
\begin{matrix}
\vz^k_{p,t},\vz^k_{s,t}\in\mathbb{R}^2, & \vz^k_{d,t}\in\mathbb{R}, \\
\vz^k_{v,t}\in[0,1], & \vz^k_{f,t}\in\mathbb{R}^F
\end{matrix}
\label{eq:particle}
\end{equation}
This structure comes from architectural inductive biases rather than attribute supervision. A spatial-softmax bottleneck localizes each particle at position $\vz^k_{p,t}$; a spatial transformer uses that position and the scale $\vz^k_{s,t}$ to crop a glimpse, whose convolutional encoding becomes the appearance code $\vz^k_{f,t}$. The decoder then places the glimpses back on a canvas using depth $\vz^k_{d,t}$ and visibility $\vz^k_{v,t}$ to determine their layering. Equation~\ref{eq:particle} therefore has the factorized form used in Section~\ref{sec:theory}: position and appearance occupy separate coordinates, and those coordinates have explicit meanings.

\begin{figure}[t]
    \centering
    \includegraphics[width=0.86\linewidth]{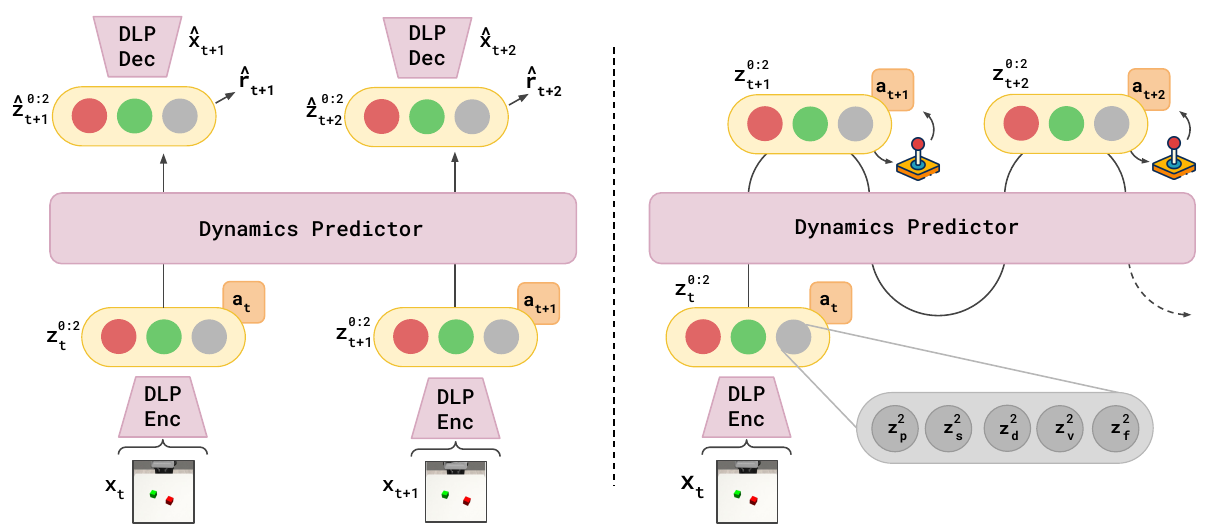}
    \caption[Architecture of \OurMethod{}]{Architecture of \OurMethod{}. Particles carry named
    position and appearance coordinates; the aggregator is the only module that mixes across
    entities, and the reward gradient is stopped at its input.}
    \label{fig:dlpwm}
\end{figure}

To build a world model we condition the dynamics predictor on the agent's actions,
$\vh_{t+1}^{0:K} = f_{\phi}(\vz_{0:t}^{0:K},\,\va_{0:t})$, so that dynamics operates in a structured
latent space where information about each entity stays separated across particles. Policy learning
and reward prediction require relational reasoning \emph{across} entities, so a learned \emph{particle
aggregator} $g_\xi$ (Figure~\ref{fig:dlpwm}) maps $\vz_t^{0:K}$ to a fixed-size summary $\vg_t$ used by all downstream heads.
Following DreamerV3~\citep{hafner2023dreamer3}, the reward head outputs a categorical distribution
over a symlog-spaced two-hot target,
\begin{equation}
    \mathcal{L}_{\mathrm{reward}}(\xi) \;=\; -\,\mathbb{E}_t\!\left[\log r_{\xi}\!\left(r_t \,\big|\, g_{\xi}\!\left(\mathrm{sg}\!\left[\vz_t^{0:K}\right]\right)\right)\right],
    \label{eq:reward_sg}
\end{equation}
where $\mathrm{sg}[\cdot]$ denotes a stop-gradient. The reward is relational: for example, it can depend on the distance between an object and its goal. If this gradient were allowed to shape the encoder, the easiest solution could be to encode such relations directly into a particle. That would let one token represent multiple entities and weaken the one-particle-per-entity structure on which the factorization depends. With the stop-gradient, the encoder is instead shaped by reconstruction and dynamics, while relations are computed in the aggregator (Appendix~\ref{app:stopgrad}).

\paragraph{Aggregation and behaviour learning.} The aggregator $g_\xi$ is the only module in the policy and value pathway that mixes information across particles. We concatenate each particle's attributes into a token $\vp_t^k$ and process the resulting set with a two-stage transformer adapted from the Entity Interaction Transformer (EIT) of~\citet{haramati2024ecrl}. The first stage uses permutation-equivariant self-attention; the second uses cross-attention with learned queries to pool the set into $\vg_t$. The reward head, actor, and critic each use an \emph{independent} aggregator (Appendix~\ref{app:comb_arch}). The aggregator begins with a trainable linear projection $W_{\mathrm{proj}}$. As shown in Section~\ref{sec:dial}, this projection can absorb any linear scramble, while Section~\ref{sec:exp_dose} measures the part that it cannot. We train a DreamerV3-style actor--critic on $\vg_t$ for $H{=}10$ imagination steps and use an online MPPI planner, following TD-MPC2~\citep{hansen2024tdmpc2}, to select actions. Details are in Appendix~\ref{app:training}.

\section{\OurMethod{}: In- and Out-of-Distribution Policy Learning}
\label{sec:exp_policy_learning}

\begin{figure}[t]
    \centering
    \includegraphics[width=0.7\linewidth]{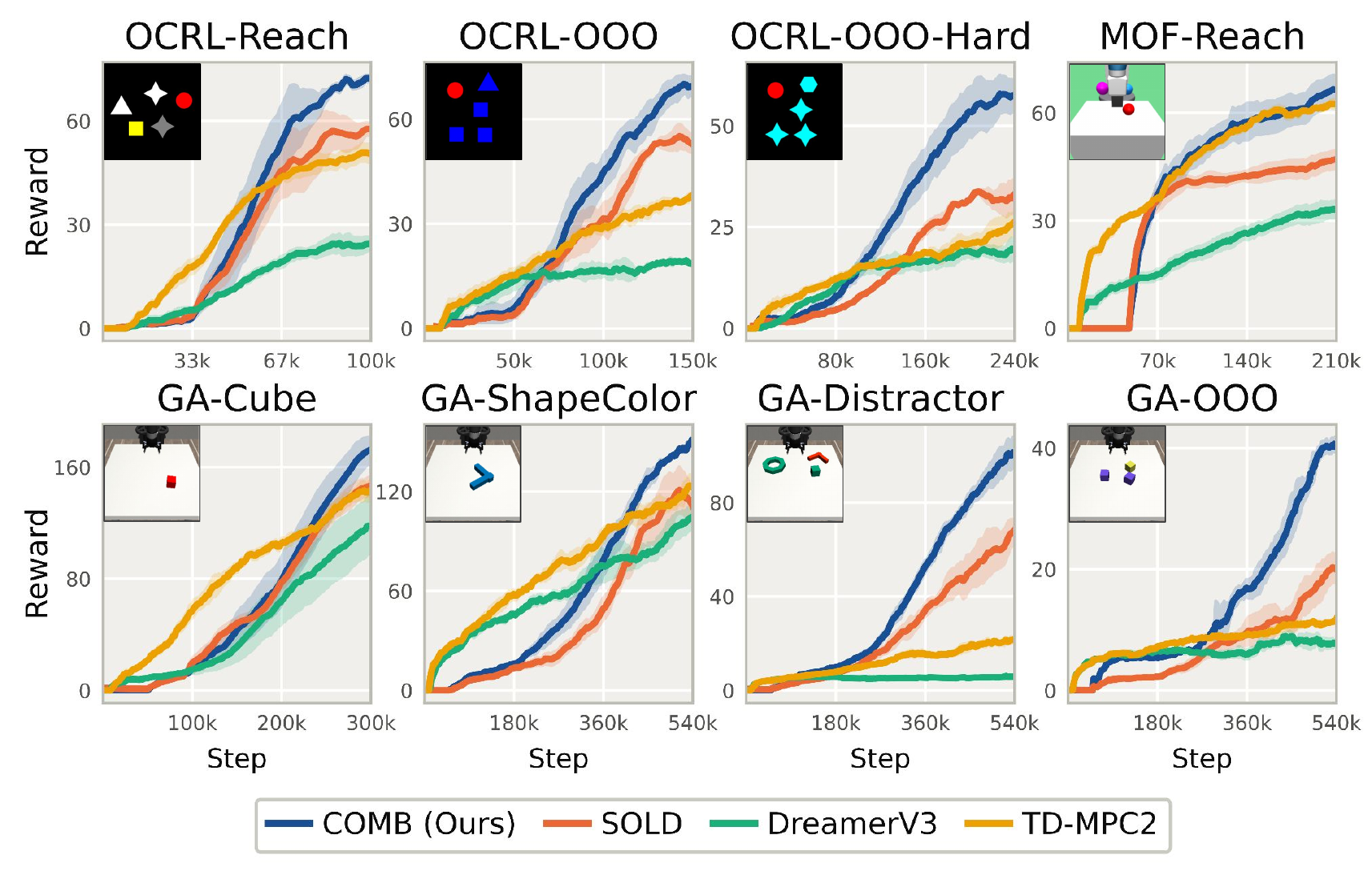}
    \caption[Online policy learning curves]{Online policy learning curves across eight control tasks,
    each shown by an inset render (full resolution in Figure~\ref{fig:envs}). Shaded regions denote
    standard error over three seeds.}
    \label{fig:policy_learning_online}
\end{figure}

\paragraph{Setup.}\label{sec:exp_setup} We evaluate three task families spanning 2D and 3D, sparse and dense rewards, and discrete and continuous actions (insets of Figure~\ref{fig:policy_learning_online}; Appendix~\ref{app:envs}): the sparse-reward 2D \textbf{OCRL} suite~\citep{yoon2023investigation} (\emph{Reach}, \emph{OddOneOut}, and \emph{OOO-Hard} over 5 shapes $\times$ 5 colours), the dense-reward 3D \textbf{MOF-Reach}~\citep{mosbach2025sold}, and our \textbf{Generalization Arena (GA)}, a Robosuite~\citep{Zhu2020Robosuite} manipulation benchmark whose objects are parameterized by shape, colour, and spawn region. Baselines are \textbf{DreamerV3}~\citep{hafner2023dreamer3}, a holistic latent world model; \textbf{TD-MPC2}~\citep{hansen2024tdmpc2}, a model-predictive baseline without pixel reconstruction; and \textbf{SOLD}~\citep{mosbach2025sold}, a slot-based world model whose slots are unstructured embeddings. We use the public implementations with default hyperparameters, parameter counts matched to \OurMethod{} as closely as practical, $64{\times}64$ RGB observations, and an update every 5 environment steps (Appendix~\ref{app:baselines}). All methods receive the same number of environment steps; in 3D, \OurMethod{} and SOLD start policy learning after 50k steps, so the other baselines get 50k more policy-learning steps. \OurMethod{}, including every dose arm, acts through an MPPI planner initialized by its actor, as in TD-MPC2, whereas DreamerV3 acts directly from its actor.

\paragraph{Held-out combinations.} A compositional claim requires held-out \emph{combinations} of attributes, which existing manipulation suites rarely provide. The Generalization Arena is designed around this setting. We use two types of held-out split, and the distinction matters for the analyses that follow. Most splits hold out \emph{appearance}: shape $\times$ colour combinations in OCRL-OOO-Hard and GA-ShapeColor, an unseen target colour among distractors in GA-Distractor, or an unseen hue band in GA-OOO. \OurMethod{} represents shape and colour jointly in its learned appearance code. Two splits instead hold out combinations of appearance and \emph{position}, which is inferraaaaaed by a separate mechanism and therefore provide the direct test of the factorization considered in Section~\ref{sec:theory}. In GA-Cube, a red or blue cube can spawn in one of four quadrants, with $2$ of the $8$ (colour, quadrant) cells held out; this turns the toy example into a manipulation task. OCRL-Reach uses $4$ colours and $4$ quadrants and holds out $4$ of $16$ cells. Exact splits and their motivation are given in Appendices~\ref{app:ocrl} and~\ref{app:ga}.

\paragraph{In distribution.} \OurMethod{} has the highest mean final return on seven of the eight tasks and ties TD-MPC2 on MOF-Reach (Figure~\ref{fig:policy_learning_online}). The difference is most pronounced on OCRL, where identifying the task-relevant objects is an important exploration bottleneck. \OurMethod{} also reconstructs and predicts more accurately than DreamerV3 (Appendix~\ref{app:recon_pred}), an advantage separate from how its code is organized.

\paragraph{Out of distribution.} On held-out attribute combinations, \OurMethod{} has the highest return among the compared methods, but the pattern differs by the type of shift (Table~\ref{tab:ood_compgen}). When the task requires ignoring a distractor, separating entities already accounts for much of the difference: the slot-based model narrows the gap to \OurMethod{}, while the holistic models remain far lower. When the target must instead be identified by comparing attributes across entities, entity separation alone helps less, and the slot-based model falls back toward the holistic baselines. The lower block holds out position $\times$ colour, the setting of Section~\ref{sec:theory}. On GA-Cube, \OurMethod{} loses $6\%$ of its in-distribution return on held-out cells, compared with losses of $36$--$43\%$ for the baselines, including SOLD. On OCRL-Reach the differences are smaller: \OurMethod{} and SOLD lose similar shares ($12\%$ and $11\%$), TD-MPC2 loses $21\%$, and \OurMethod{} retains the highest held-out return.

\begin{table}[t]
    \centering\small
    \renewcommand{\arraystretch}{1.1}\setlength{\tabcolsep}{2.5pt}
    \begin{tabular}{l cccc}
        \toprule
        \textbf{OOD evaluation} & \textbf{\OurMethod{}} & \textbf{SOLD} & \textbf{DreamerV3} & \textbf{TD-MPC2} \\
        \midrule
        \multicolumn{5}{l}{\emph{appearance $\times$ appearance}}\\
        OCRL-OOO-Hard {\scriptsize 6/25} & $\mathbf{56.4}\pm4.3$ {\scriptsize$(-2\%)$} & $24.2\pm3.1$ {\scriptsize$(-25\%)$} & $18.6\pm2.3$ {\scriptsize$(-3\%)$} & $30.2\pm3.7$ {\scriptsize$(+18\%)$} \\
        GA-ShapeColor {\scriptsize 2/9} & $\mathbf{121.1}\pm5.2$ {\scriptsize$(-18\%)$} & $90.8\pm7.6$ {\scriptsize$(-21\%)$} & $81.0\pm9.9$ {\scriptsize$(-21\%)$} & $41.2\pm4.3$ {\scriptsize$(-66\%)$} \\
        GA-Distractor {\scriptsize 1/4 col.} & $\mathbf{100.9}\pm7.1$ {\scriptsize$(0\%)$} & $64.5\pm4.7$ {\scriptsize$(-3\%)$} & $4.3\pm1.7$ {\scriptsize\textcolor{gray}{$(-26\%)$}} & $9.3\pm2.1$ {\scriptsize\textcolor{gray}{$(-56\%)$}} \\
        GA-OOO {\scriptsize hue band} & $\mathbf{36.9}\pm3.2$ {\scriptsize$(-8\%)$} & $14.6\pm4.1$ {\scriptsize$(-27\%)$} & $4.5\pm1.5$ {\scriptsize\textcolor{gray}{$(-42\%)$}} & $9.2\pm1.9$ {\scriptsize\textcolor{gray}{$(-19\%)$}} \\
        \midrule
        \multicolumn{5}{l}{\emph{position $\times$ appearance}}\\
        OCRL-Reach {\scriptsize 4/16} & $\mathbf{63.0}\pm1.9$ {\scriptsize$(-12\%)$} & $50.8\pm3.0$ {\scriptsize$(-11\%)$} & $28.9\pm3.8$ {\scriptsize$(+20\%)$} & $39.9\pm3.7$ {\scriptsize$(-21\%)$} \\
        GA-Cube {\scriptsize 2/8} & $\mathbf{160.9}\pm5.4$ {\scriptsize$(-6\%)$} & $83.1\pm7.2$ {\scriptsize$(-43\%)$} & $74.7\pm12.4$ {\scriptsize$(-36\%)$} & $81.5\pm7.7$ {\scriptsize$(-43\%)$} \\
        \bottomrule
    \end{tabular}
    \caption[OOD generalization]{Held-out return at the budgets of Figure~\ref{fig:policy_learning_online}
    (OCRL-Reach 100K, OCRL-OOO-Hard 250K, GA-Cube 300K, other GA 550K), 3 seeds $\times$ 10 episodes.
    In parentheses: change relative to the method's own final in-distribution return. Next to each
    task: held-out cells (Appendix~\ref{app:envs}). At low in-distribution return the relative change
    is dominated by noise (positive changes and grey entries).}
    \label{tab:ood_compgen}
\end{table}

\paragraph{What this cannot show.} Figure~\ref{fig:policy_learning_online} and Table~\ref{tab:ood_compgen} are the usual end-to-end comparison and do not isolate the source of the gap: \OurMethod{} differs from the baselines in encoder, information content, and heads, and its perception is also better. On appearance $\times$ appearance splits, the encoder may also map an unseen (shape, colour) pair onto a code seen in training (Appendix~\ref{app:ood_compgen}). Isolating format requires holding encoder, information, and head fixed and changing only the coordinates the head receives.

\section{Dosing Representation Entanglement}
\label{sec:dial}

We next ask what scrambling a factorized code should cost a policy, and build an instrument that scrambles a frozen \OurMethod{} by a controlled amount while preserving its information exactly.

\paragraph{Scrambling the code.} Consider an invertible map $\psi$ applied to the code from Section~\ref{sec:theory} before it reaches any head. The transformed code $\psi(z)$ contains exactly the same information as $z$, but Eq.~\ref{eq:parallelogram} is preserved only when $\psi$ is linear, since linear maps are the ones that preserve sums and differences.

\begin{proposition}[What a head learns from seen combinations]\label{prop:factor}
Consider linear readouts fitted on a set $\mathcal{S}$ of seen $(p,f)$ combinations that links every
attribute value to every other through a chain of seen combinations (the smallest such set has
$P{+}F{-}1$ elements).
\begin{enumerate}[label=(\alph*),leftmargin=1.6em,itemsep=1pt,topsep=2pt]
    \item \textbf{A factorized code transfers.} Two readouts that agree on $\mathcal{S}$ agree on all
          $P{\times}F$ combinations.
    \item \textbf{Linear scrambling is free.} Part~(a) still holds after any invertible linear map,
          however badly conditioned.
    \item \textbf{Nonlinear scrambling is not.} After an invertible nonlinear map, part~(a) can fail.
          In the extreme, two readouts can agree on $\mathcal{S}$ yet take arbitrary values on every
          other combination, so all $P{\times}F$ must be seen.
\end{enumerate}
\end{proposition}

In the toy example, the three seen combinations form the required chain (proofs in
Appendix~\ref{app:theory}). Part~(b) matters most in practice: our heads are nonlinear, but each begins
with a trainable linear layer that absorbs any linear $\psi$, so whether a representation is effectively
entangled depends on the head that reads it. Parts~(a) and~(b) are close to results on extrapolation with
additive models~\citep{lachapelle2023additive} and identifiability of object-centric
codes~\citep{brady2023provably}, while disentanglement alone does not guarantee compositional
generalization through learned decoders~\citep{montero2021role,schott2022visual}; our contribution is
to test this distinction inside a policy-learning system.

\paragraph{Measuring the damage.} Real transformations lie between the two extremes of Proposition~\ref{prop:factor}. Since only the nonlinear part of $\psi$ matters, we fit the best affine map from original to scrambled tokens and record the share of variance it cannot explain, the \emph{entanglement dose}
\begin{equation}
\dose(\psi) \;=\; 1 - R^2\big(\text{best affine fit to } \psi\big) \;\in\; [0,1],
\label{eq:dose}
\end{equation}
with $R^2{=}1-\sum\mathrm{SSE}/\sum\mathrm{SST}$ pooled over all coordinates of the tokens as the heads receive them, on held-out episodes. It is $0$ when $\psi$ is linear on the data and grows as more of $\psi$ escapes the first linear layer. With bounded readout weights, disagreement on an unseen combination is at most proportional to the nonlinear residual of $\psi$ (Appendix~\ref{app:theory}); the bound is not a function of $\dose$, so a cost rising with dose is an empirical prediction.

\paragraph{What this predicts.} In RL, ``seen'' means visited, so Proposition~\ref{prop:factor} applies to ordinary training as well as to held-out tests. It predicts:
\begin{enumerate}[label=\textbf{P\arabic*.},ref=P\arabic*,leftmargin=2.2em,itemsep=1pt,topsep=2pt]
    \item\label{pred:linear} \textbf{A linear scramble costs nothing}, however badly conditioned
          (part~(b)).
    \item\label{pred:dose} \textbf{A nonlinear scramble lowers return at a fixed budget, increasingly
          with $\dose$}, because each visited combination tells the heads less about those not yet
          visited (part~(c) and the graded bound).
    \item\label{pred:transfer} \textbf{Out of distribution, it erodes transfer.} At matched
          in-distribution skill, a dose-zero policy should act on unseen combinations of attributes
          held in separate codes as well as on seen ones (part~(a)), and a dosed policy should fall
          short, increasingly with $\dose$. A more expressive head should not close the gap, since
          capacity cannot supply a constraint the data never contained.
% SHARED-ARM (withheld; restore if reviewers ask). Backup: scratchpad/iclr.pre_noshared.tex
\iffalse
    \item\label{pred:scope} \textbf{Does it matter where the scramble lands?} A head that sums
          per-object contributions reads a scene across objects the way it reads one object across
          attributes, so for it only the amount should matter. A head that \emph{compares} objects,
          as attention does, can cancel any perturbation shared by every object, so for it a
          scramble spread evenly over the scene may cost far less than one confined to each entity.
\fi
\end{enumerate}

\paragraph{Construction.} We implement this continuum with a map $\psi_\lambda$ applied to the tokens of a \emph{frozen} \OurMethod{} at the input of every head. Each token $\vp$ is split into halves $(\vu,\vv)$; each coupling layer permutes coordinates, so that across layers every coordinate is updated equally often and position and appearance coordinates mix, and then sets
\begin{equation}
  \vu \leftarrow \vu, \qquad \vv \leftarrow \vv + s_i\, t_i(\vu),
  \label{eq:coupling}
\end{equation}
with $t_i$ a frozen random MLP and $s_i$ calibrated so that $\mathrm{std}(s_i t_i(\vu))=\lambda\,\mathrm{std}(\vv)$. Each layer inverts in closed form, so information preservation is a \emph{guarantee} rather than a measurement, and its Jacobian is unit triangular ($\det J{=}1$), so the map neither compresses nor expands the token distribution. A frozen \OurMethod{} with a given mixer is an \emph{arm}, and arms of increasing $\lambda$ form a \emph{ladder}; $\lambda$ is only a handle, and we report the dose $\dose$ each arm realizes on its own suite.

\paragraph{Two controls a switch cannot express.} All arms share the same whitening, clamp, and calibration pipeline (Appendix~\ref{app:mixer}). The \emph{calibrated placebo}, a frozen random orthogonal map inside this pipeline, controls for the apparatus itself. The \emph{conditioning-matched linear twins} address the concern that nonlinear maps are merely harder to optimize: each is a linear map matched to a coupling arm's conditioning, one per axis because no linear map can match both Jacobian and covariance conditioning, so a coupling arm that underperforms its twin is not explained by conditioning on that axis. With the identity, these form the \emph{dose-zero controls}.

% SHARED-ARM (withheld; restore if reviewers ask)
\iffalse
\paragraph{The scope axis (Appendix~\ref{app:scope}).} To ask \ref{pred:scope} we keep Eq.~\ref{eq:coupling} and change
only where each layer's perturbation lands. \textsc{Within-entity} mixing adds each token's own term,
$\vv_k \leftarrow \vv_k + s_i\,t_i(\vu_k)$. \textsc{Scene-shared} mixing computes the same terms and
adds their average to every token,
\begin{equation}
  \vv_k \;\leftarrow\; \vv_k + s_i\,\frac{1}{N}\sum_{j=1}^{N} t_i(\vu_j),
  \label{eq:shared}
\end{equation}
so each token's perturbation now depends on every entity and is identical across tokens. Nets,
permutations, inputs and the gain rule are the same, and so is $\lambda$: the two arms differ only in
where the perturbation is delivered. The added term still depends only on preserved halves, so the
scene Jacobian stays unit triangular, $\det J\!=\!1$, and the inverse is exact with no side
information. Because the average runs over all tokens, the map is blind to particle order, and the
same frame gives the same policy input however particles bind to objects. The two arms are the
natural extremes: a cross-entity scramble that treats the other entities symmetrically can only add a
term shared by the scene, while one that singles out particular entities needs a content-based rule
for choosing them, a variant we report in Appendix~\ref{app:mixer}.
\fi

\section{What Entanglement Costs a Policy}
\label{sec:exp_dose}

\subsection{Offline: Controlled Coverage}
\label{sec:exp_offline}

We first test Proposition~\ref{prop:factor} without exploration, optimization, or imagination: on frozen \OurMethod{} tokens we bin position and appearance into a $4{\times}4$ grid, build an additive target, hold out $4$ cells while keeping the chain condition, and fit a linear head and an MLP on the rest (Appendix~\ref{app:theory}, Table~\ref{tab:offline_dose}). The identity and placebo recover the held-out cells exactly (parts~(a) and~(b); \ref{pred:linear}). With the linear head, held-out error rises with $\dose$ and exceeds the error on seen cells at every nonzero dose (part~(c)). The MLP fits the seen cells nearly perfectly at every dose yet still loses on held-out cells, so capacity does not recover what the scramble removed (\ref{pred:transfer}).

\paragraph{Mixing within attributes.} Our mixer crosses position and appearance coordinates, which leaves open whether the cost requires crossing attributes. It does not: the same flow applied within the position and within the appearance coordinates separately, keeping each attribute in its own coordinates, gives at matched dose ($\dose{=}0.06$ against $0.05$) a held-out risk of $0.25$ against $0.04$ with the linear head and $0.18$ against $0.02$ with the MLP, and lowers the linear readability of position to $R^2{=}0.54$ against $0.98$ (Table~\ref{tab:offline_blockdiag}). Separate coordinates are therefore not enough; each attribute must also stay linearly readable. The same control shows that $\dose$, a variance share over the whole token, can understate damage confined to a few coordinates, which is why Section~\ref{sec:exp_addressability} measures readability directly.

\subsection{Online: Inside the Full RL System}

We sweep the same dial inside the full RL system. Two suites are the position--colour splits of Section~\ref{sec:exp_policy_learning}, OCRL-Reach (2D, sparse reward) and GA-Cube (3D, dense reward), the clearest test of \ref{pred:transfer} because \OurMethod{} infers position and colour by separate mechanisms; the third, OCRL-OOO-Hard, crosses shape with colour and defines the target by comparing appearance across objects. For each suite we freeze a pretrained \OurMethod{}, shared by all arms, and train reward head, actor, and critic from scratch on the mixed tokens of the training cells only (on OCRL-Reach, the minimal chain of $7$ of $16$ cells rather than the $12$ of Table~\ref{tab:ood_compgen}); since only the heads are retrained, these returns are not comparable with Table~\ref{tab:ood_compgen}. Budgets, seeds, and per-arm results are in Appendix~\ref{app:dose_extended}.

\begin{figure}[t]
    \centering
    \includegraphics[width=\linewidth]{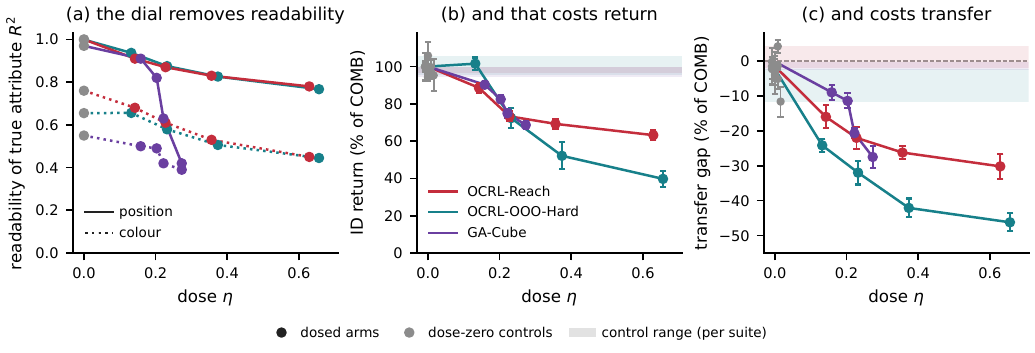}
    \caption[Dose--response]{\textbf{One dial, three suites.} Every arm is an exact bijection of
    \OurMethod{}'s representation, and each suite is plotted against its own measured $\dose$.
    \textbf{(a)} $R^2$ of an affine probe from the representation the heads receive to each object's
    true position (solid) and colour (dotted). \textbf{(b)} In-distribution return at the end of a
    fixed budget, \% of \OurMethod{}. \textbf{(c)} Transfer gap: held-out minus in-distribution return
    at matched in-distribution skill, \% of \OurMethod{}. Grey points: dose-zero controls; tinted
    bands: each suite's control range. Mean $\pm$ s.e.m.\ over seeds; per-arm numbers in
    Table~\ref{tab:online_dose_pa}.}
    \label{fig:dose_response}
\end{figure}

\paragraph{The cost grows with the dose.} Across all suites, in-distribution return at a fixed budget decreases as $\dose$ increases (Figure~\ref{fig:dose_response}b). At the highest dose, the policy loses $37\%$ of \OurMethod{}'s return on OCRL-Reach, $31\%$ on GA-Cube, $60\%$ on OCRL-OOO-Hard, and $52\%$ on MOF-Reach, the fourth suite without held-out cells (Appendix~\ref{app:dose_extended}). Along each ladder all arms train on the same cells for the same budget and read the same information, only in different coordinates.

\paragraph{A linear scramble costs nothing.} The dose-zero arms (the identity, an orthogonal placebo, and the linear twins) remain within $6\%$ of \OurMethod{} on every suite, with no difference resolved from it (\ref{pred:linear}). This band sets the resolution of the experiment; every dosed arm on the two position $\times$ colour suites falls below it, the weakest already by $10$--$11\%$. The linear twins rule out conditioning as the cause: they stay inside the band although each is matched to a coupling arm that loses $18$--$28\%$ (Appendix~\ref{app:dose_extended}). The remaining difference is therefore the nonlinearity measured by $\dose$, and at a fixed budget the entangled representation leads to lower return from the same experience (\ref{pred:dose}). A standard binary ablation using only a linear mixer would have seen at most the $6\%$ control range and could therefore miss this effect.

\subsection{From Dose to Readability and Transfer}
\label{sec:exp_addressability}

\paragraph{What the dial removes.} The dose measures entanglement of the whole token, not which attributes a head can no longer read, and Section~\ref{sec:exp_offline} identifies per-attribute readability as what matters. We therefore probe each arm with an affine map, held out by episode, from the representation the heads receive to each object's true position and colour; affine, because the aggregator begins with a per-token linear projection. \OurMethod{} and all controls read position at $R^2\geq0.97$, and readability of both attributes falls with dose on every suite (Figure~\ref{fig:dose_response}a). Since every arm is a bijection, no information is removed, only linear access to it, which the heads must rebuild from the states they visit. $R^2$ compares within a suite only, because in 3D the fixed camera confines the workspace to a small part of the frame (Appendix~\ref{app:dose_extended}). On an absolute scale, over all $18$ arms of OCRL-OOO-Hard and MOF-Reach, return as a share of \OurMethod{}'s falls with the probe's absolute position error at $r{=}{-}0.89$ (${-}0.97$ over the dosed arms), whereas $R^2$ correlates with it only at $r{=}0.56$.

\paragraph{Transfer to unseen combinations.} Proposition~\ref{prop:factor} concerns combinations the policy never visits, so we measure transfer at matched skill, since held-out return at the end of training conflates transfer with how much was learned. The \emph{transfer gap} is held-out minus in-distribution return, averaged over evaluations where in-distribution return lies between $60\%$ and $90\%$ of \OurMethod{}'s final return; its sign holds for every band we tested (Appendix~\ref{app:dose_extended}). On the position $\times$ colour suites the dose-zero policies keep their performance on held-out cells (gaps from $-3\%$ to $+4\%$ of \OurMethod{}'s return), even on OCRL-Reach, whose heads are trained on the minimal chain of $7$ of $16$ cells. This is part~(a) in the full system: a held-out cell reaches the heads as a seen position code plus a seen colour code. After mixing, it becomes a point the visited cells do not constrain in the same way (part~(c)), and the dosed arms lose $9$--$30\%$ of \OurMethod{}'s return, more at higher dose ($p{<}10^{-4}$ against the controls on both suites; Figure~\ref{fig:dose_response}c). The dial therefore costs transfer, not only learning speed (\ref{pred:transfer}).

\paragraph{The gap follows what the task reads.} On OCRL-OOO-Hard the transfer gap is larger, $24$--$46\%$ against at most $12\%$ for the controls, although the dial damages both OCRL representations similarly (Figure~\ref{fig:dose_response}a) and OCRL-Reach uses fewer training cells. What differs is the role of the held-out attribute. On OCRL-Reach and GA-Cube colour is a nuisance: the policy acts on position, which a held-out cell leaves at a seen value. On OCRL-OOO-Hard the held-out cell changes the appearance the policy compares across objects to find the target, so distortion reaches the decision directly. The controls' loss of up to $12\%$ there fits the case in Section~\ref{sec:theory} of two attributes sharing one code, and the encoder may also map an unseen pair onto a seen code (Appendix~\ref{app:ood_compgen}). Transfer can also degrade first: at $\dose{=}0.13$ the policy matches \OurMethod{} in distribution but loses $24\%$ on held-out combinations.

\section{Discussion and Conclusion}
\label{sec:discussion}

We asked whether attribute factorization, beyond entity separation, matters for policy learning when information content is held fixed. \OurMethod{}, which combines both with online model-based RL, attains the highest or tied-highest return on all eight tasks and all held-out splits at comparable parameter and sample budgets. The dose experiments cleanly isolate representation \emph{format}: entangling coordinates while keeping underlying information intact lowers return and reduces transfer to unvisited attribute combinations, with performance penalties scaling monotonically with dose.

Each part of Proposition~\ref{prop:factor} mirrors dynamics in the full system. Part~(a) establishes the transfer mechanism: factorizing attributes into separate codes enables policy heads to generalize across combinations, reducing the required environmental interactions from the product to the sum of attribute values. However, separate codes alone are insufficient if policy readouts cannot isolate them (Section~\ref{sec:exp_offline}); transfer requires each attribute to remain linearly readable, which \OurMethod{} provides for spatial coordinates by construction. While dose experiments fix entity separation to isolate attribute formatting, entity separation itself remains key for ignoring distractors (Section~\ref{sec:exp_policy_learning}). Part~(b) clarifies representation ``format'': because a trainable linear layer absorbs linear scrambles, a linearly mixed code—even one classified as entangled by standard disentanglement metrics~\citep{locatello2019challenging}—does not impair policy learning. Disentanglement utility is thus a joint property of the representation together with the head that reads it~\citep{higgins2017darla,vansteenkiste2019disentangled,locatello2019challenging}.

Part~(c) reconciles conflicting findings in prior literature. Representation costs are graded rather than binary, frequently surfacing on unvisited attribute combinations before impacting in-distribution return. Consequently, mild scrambles or in-distribution-only evaluations act as placebos, obscuring representation defects. Because held-out attribute combinations also test encoder coverage (Appendix~\ref{app:ood_compgen}), representation ablations in RL should adhere to three guidelines: measure and report scrambling dose, evaluate held-out alongside in-distribution performance at matched skill, and test attribute combinations generated by separate encoder mechanisms.

Named coordinates move beyond readout readability to direct latent \emph{addressability} allowing downstream control via objectives written directly over explicit spatial ($z_p$) and appearance ($z_f$) coordinates without training task heads, reward models, or goal images. Driven zero-shot by model-predictive path integral planning (COMB-MPPI; Appendix~\ref{sec:exp_mppi}), a frozen \OurMethod{} world model recovers most of the fully trained policy's return on OCRL tasks. Unlike goal-conditioned planners that require visual target images and struggle with episode-dependent relational tasks (e.g., ``reach the odd-one-out'' or ``reach $A$ while avoiding $B$''), and unlike unstructured slot models (e.g., SOLD) whose latent dimensions lack explicit alignment, named coordinates allow rich, programmatic constraints to be specified declaratively. This opens a promising path toward zero-shot, reward-free control directly from mathematical or symbolic task descriptions.

\paragraph{Limitations.} \OurMethod{}'s particles are two-dimensional: image-plane position, scale, and a depth that orders layers rather than measuring distance. This suffices for our fixed-camera 3D suites, but it factorizes the image rather than the scene. Distance to the camera has no independent coordinate and moves image position and scale together, meaning that objects distinct in the physical world can share a particle coordinate. Crucially, this 2D projection suffers from occlusion problems, where overlapping objects become fundamentally entangled or lost entirely from the state representation despite remaining physically distinct. Tasks that depend on full 3D spatial reasoning, such as complex insertion or stacking under heavy occlusion, are therefore outside our current scope. Recent self-supervised 3D object-centric frameworks, such as 3D-DLP~\citep{zhang20263ddlp} and ParticleSplat~\citep{he2026particlesplat}, offer robust solutions for extracting explicit 3D volumetric and geometric representations. Integrating these three-dimensional particle formulations into the \OurMethod{} model family represents a highly promising direction for extending object-centric policy learning to the full complexity of the physical world.

\section*{Acknowledgments}
Stefano Ferraro was supported by the Research Foundation Flanders (FWO), grant number V431625N, and by the Flemish Government through the AI Research Program.

% \section*{AI Disclosure and Code Availability}
% In this work, we used generative AI tools for implementing methods. We have not used generative AI tools for generating synthetic datasets, developing theoretical models or conceptual frameworks, formulating or proving mathematical claims, proposing hypotheses, designing experiments. Additionally, we used generative AI tools for editing and revising the manuscript to improve readability, refactoring software code, and searching for or retrieving relevant literature. We have reviewed all AI-assisted work: LLM-generated code implementation and refactoring were thoroughly tested, executed, and verified for correctness by the authors, and all text revisions and literature references were manually inspected for technical accuracy and proper attribution. We take responsibility for the final content of this work, including text, claims, or artifacts produced with the aid of generative AI.

\bibliography{iclr2027_conference}

@article{ha2018wm,
  title={World models},
  author={Ha, David and Schmidhuber, J{\"u}rgen},
  journal={arXiv preprint arXiv:1803.10122},
  year={2018}
}

@inproceedings{hafner2020dreamer2,
  title={Mastering Atari with Discrete World Models},
  author={Hafner, Danijar and Lillicrap, Timothy P and Norouzi, Mohammad and Ba, Jimmy},
  booktitle={International Conference on Learning Representations},
  year={2021}
}

@article{hafner2023dreamer3,
  title={Mastering diverse control tasks through world models},
  author={Hafner, Danijar and Pasukonis, Jurgis and Ba, Jimmy and Lillicrap, Timothy},
  journal      = {Nature},
  volume       = {640},
  pages        = {647--653},
  year         = {2025},
  doi          = {10.1038/s41586-025-08744-2},
}

@article{hafner2025dreamer4,
  title={Training Agents Inside of Scalable World Models},
  author={Hafner, Danijar and Yan, Wilson and Lillicrap, Timothy},
  journal={arXiv preprint arXiv:2509.24527},
  year={2025}
}

@inproceedings{hansen2024tdmpc2,
title={{TD}-{MPC}2: Scalable, Robust World Models for Continuous Control},
author={Nicklas Hansen and Hao Su and Xiaolong Wang},
booktitle={The Twelfth International Conference on Learning Representations},
year={2024},
url={https://openreview.net/forum?id=Oxh5CstDJU}
}

@article{williams2017mppi,
  title={Model predictive path integral control: From theory to parallel computation},
  author={Williams, Grady and Aldrich, Andrew and Theodorou, Evangelos A.},
  journal={Journal of Guidance, Control, and Dynamics},
  volume={40},
  number={2},
  pages={344--357},
  year={2017},
  publisher={American Institute of Aeronautics and Astronautics}
}

@InProceedings{bruce2024genie,
  title = 	 {Genie: Generative Interactive Environments},
  author =       {Bruce, Jake and Dennis, Michael D and Edwards, Ashley and Parker-Holder, Jack and Shi, Yuge and Hughes, Edward and Lai, Matthew and Mavalankar, Aditi and Steigerwald, Richie and Apps, Chris and Aytar, Yusuf and Bechtle, Sarah Maria Elisabeth and Behbahani, Feryal and Chan, Stephanie C.Y. and Heess, Nicolas and Gonzalez, Lucy and Osindero, Simon and Ozair, Sherjil and Reed, Scott and Zhang, Jingwei and Zolna, Konrad and Clune, Jeff and Freitas, Nando De and Singh, Satinder and Rockt\"{a}schel, Tim},
  booktitle = 	 {Proceedings of the 41st International Conference on Machine Learning},
  pages = 	 {4603--4623},
  year = 	 {2024},
  volume = 	 {235},
  month = 	 {21--27 Jul},
  publisher =    {PMLR},
  url = 	 {https://proceedings.mlr.press/v235/bruce24a.html},
}

@article{ferraro2023focus,
  title={FOCUS: object-centric world models for robotic manipulation},
  author={Ferraro, Stefano and Mazzaglia, Pietro and Verbelen, Tim and Dhoedt, Bart},
  journal={Frontiers in Neurorobotics},
  volume={19},
  pages={1585386},
  year={2025},
  publisher={Frontiers Media SA}
}

@inproceedings{mosbach2025sold,
title={{SOLD}: Slot Object-Centric Latent Dynamics Models for Relational Manipulation Learning from Pixels},
author={Malte Mosbach and Jan Niklas Ewertz and Angel Villar-Corrales and Sven Behnke},
booktitle={Forty-second International Conference on Machine Learning},
year={2025},
url={https://openreview.net/forum?id=XOUpHJPYRX}
}

@article{burgess2019monet,
  title={MONet: Unsupervised Scene Decomposition and Representation},
  author={Burgess, Christopher P. and Matthey, Loic and Watters, Nicholas and Kabra, Rishabh and Higgins, Irina and Botvinick, Matt and Lerchner, Alexander},
  journal={arXiv preprint arxiv.1901.11390},
  year={2019}
}

@inproceedings{yoon2023investigation,
  title={An Investigation into Pre-Training Object-Centric Representations for Reinforcement Learning},
  author={Yoon, Jaesik and Wu, Yi-Fu and Bae, Heechul and Ahn, Sungjin},
  booktitle={International Conference on Machine Learning},
  pages={40147--40174},
  year={2023},
  organization={PMLR}
}

@inproceedings{veerapaneni2019op3,
  title={Entity Abstraction in Visual Model-Based Reinforcement Learning},
  author={Veerapaneni, Rishi and Co-Reyes, John D. and Chang, Michael and Janner, Michael and Finn, Chelsea and Wu, Jiajun and Tenenbaum, Joshua and Levine, Sergey},
  booktitle={Proceedings of the Conference on Robot Learning},
  pages={1439--1456},
  year={2020},
  volume={100},
  publisher={PMLR}
}

@article{chen2022transdreamer,
  title={Transdreamer: Reinforcement learning with transformer world models},
  author={Chen, Chang and Wu, Yi-Fu and Yoon, Jaesik and Ahn, Sungjin},
  journal={arXiv preprint arXiv:2202.09481},
  year={2022}
}

@inproceedings{micheli2023transformers,
title={Transformers are Sample-Efficient World Models},
author={Vincent Micheli and Eloi Alonso and Fran{\c{c}}ois Fleuret},
booktitle={The Eleventh International Conference on Learning Representations },
year={2023},
url={https://openreview.net/forum?id=vhFu1Acb0xb}
}

@inproceedings{robine2023transformerbased,
title={Transformer-based World Models Are Happy With 100k Interactions},
author={Jan Robine and Marc H{\"o}ftmann and Tobias Uelwer and Stefan Harmeling},
booktitle={The Eleventh International Conference on Learning Representations },
year={2023},
url={https://openreview.net/forum?id=TdBaDGCpjly}
}

@article{zhang2023storm,
  title={Storm: Efficient stochastic transformer based world models for reinforcement learning},
  author={Zhang, Weipu and Wang, Gang and Sun, Jian and Yuan, Yetian and Huang, Gao},
  journal={Advances in Neural Information Processing Systems},
  volume={36},
  pages={27147--27166},
  year={2023}
}

@inproceedings{wu2023slotformer,
  title={SlotFormer: Unsupervised Visual Dynamics Simulation with Object-Centric Models},
  author={Wu, Ziyi and Dvornik, Nikita and Greff, Klaus and Kipf, Thomas and Garg, Animesh},
  booktitle={The Eleventh International Conference on Learning Representations},
  year={2023}
}

@inproceedings{nakano2023interactionbased,
title={Interaction-Based Disentanglement of Entities for Object-Centric World Models},
author={Akihiro Nakano and Masahiro Suzuki and Yutaka Matsuo},
booktitle={The Eleventh International Conference on Learning Representations},
year={2023},
url={https://openreview.net/forum?id=JQc2VowqCzz}
}

@inproceedings{hafner2019planet,
  title={Learning latent dynamics for planning from pixels},
  author={Hafner, Danijar and Lillicrap, Timothy and Fischer, Ian and Villegas, Ruben and Ha, David and Lee, Honglak and Davidson, James},
  booktitle={International conference on machine learning},
  pages={2555--2565},
  year={2019},
  organization={PMLR}
}

@inproceedings{seitzer2023bridging,
  title={Bridging the gap to real-world object-centric learning},
  author={Seitzer, Maximilian and Horn, Max and Zadaianchuk, Andrii and Zietlow, Dominik and Xiao, Tianjun and Simon-Gabriel, Carl-Johann and He, Tong and Zhang, Zheng and Sch{\"o}lkopf, Bernhard and Brox, Thomas and others},
  booktitle={International Conference on Learning Representations},
  year={2023}
}

@article{zadaianchuk2023object,
  title={Object-centric learning for real-world videos by predicting temporal feature similarities},
  author={Zadaianchuk, Andrii and Seitzer, Maximilian and Martius, Georg},
  journal={Advances in Neural Information Processing Systems},
  volume={36},
  year={2023}
}

@inproceedings{meo2025masked,
title={Masked Generative Priors Improve World Models Sequence Modelling Capabilities},
author={Cristian Meo and Mircea Tudor Lic{\u{a}} and Zarif Ikram and Akihiro Nakano and Vedant Shah and Aniket Rajiv Didolkar and Dianbo Liu and Anirudh Goyal and Justin Dauwels},
booktitle={ICLR 2025 Workshop on World Models: Understanding, Modelling and Scaling},
year={2025},
url={https://openreview.net/forum?id=vRdn74Jkqp}
}

@inproceedings{daniel2022dlp,
  title={Unsupervised Image Representation Learning with Deep Latent Particles},
  author={Daniel, Tal and Tamar, Aviv},
  booktitle={International Conference on Machine Learning},
  pages={4644--4665},
  year={2022},
  organization={PMLR}
}

@article{daniel2024ddlp,
  title={DDLP: Unsupervised Object-centric Video Prediction with Deep Dynamic Latent Particles},
  author={Daniel, Tal and Tamar, Aviv},
  journal={Transactions on Machine Learning Research},
  year={2024}
}

@inproceedings{locatello2020object,
  title={Object-centric learning with slot attention},
  author={Locatello, Francesco and Weissenborn, Dirk and Unterthiner, Thomas and Mahendran, Aravindh and Heigold, Georg and Uszkoreit, Jakob and Dosovitskiy, Alexey and Kipf, Thomas},
  booktitle={Advances in Neural Information Processing Systems},
  year={2020}
}

@inproceedings{dittadi2022generalization,
  title={Generalization and Robustness Implications in Object-Centric Learning},
  author={Dittadi, Andrea and Papa, Samuele S. and De Vita, Michele and Sch{\"o}lkopf, Bernhard and Winther, Ole and Locatello, Francesco},
  booktitle={International Conference on Machine Learning},
  pages={5221--5285},
  year={2022},
  publisher={PMLR}
}

@inproceedings{kipf2022conditional,
  title={Conditional Object-Centric Learning from Video},
  author={Kipf, Thomas and van Steenkiste, Sjoerd and Minderer, Matthias and Buesing, Lars and Locatello, Francesco},
  booktitle={International Conference on Learning Representations},
  year={2022}
}

@inproceedings{kapl2025object,
  title={Are Object-Centric Representations Better at Compositional Generalization?},
  author={Kapl, Ferdinand and Karimi Mamaghan, Amir Mohammad and Seitzer, Maximilian and Johansson, Karl and Marr, Carsten and Bauer, Stefan and Dittadi, Andrea},
  booktitle={International Conference on Machine Learning},
  year={2026}
}

@article{greff2020binding,
  title={On the binding problem in artificial neural networks},
  author={Greff, Klaus and Kaufman, Raphael and Kabra, Rishabh and Dyer, Elias and Bengio, Yoshua and Schmidhuber, J{\"u}rgen},
  journal={arXiv preprint arXiv:2012.05208},
  year={2020}
}

@article{Zhu2020Robosuite,
  title={robosuite: A Modular Simulation Framework and Benchmark for Robot Learning},
  author={Yuke Zhu and Josiah Wong and Ajay Mandlekar and Roberto Mart\'{i}n-Mart\'{i}n and Abhishek Joshi and Soroush Nasiriany and Yifeng Zhu},
  journal={arXiv preprint arXiv:2009.12293},
  year={2020}
}

@article{ferraro2024representing,
  title={Representing Positional Information in Generative World Models for Object Manipulation},
  author={Ferraro, Stefano and Mazzaglia, Pietro and Verbelen, Tim and Dhoedt, Bart and Rajeswar, Sai},
  journal={arXiv preprint arXiv:2409.12005},
  year={2024}
}

@inproceedings{jiang2020scalor,
title={SCALOR: Generative World Models with Scalable Object Representations},
author={Jindong Jiang and Sepehr Janghorbani and Gerard De Melo and Sungjin Ahn},
booktitle={International Conference on Learning Representations},
year={2020},
url={https://openreview.net/forum?id=SJxrKgStDH}
}

@InProceedings{lin2020improving,
  title = 	 {Improving Generative Imagination in Object-Centric World Models},
  author =       {Lin, Zhixuan and Wu, Yi-Fu and Peri, Skand and Fu, Bofeng and Jiang, Jindong and Ahn, Sungjin},
  booktitle = 	 {Proceedings of the 37th International Conference on Machine Learning},
  pages = 	 {6140--6149},
  year = 	 {2020},
  volume = 	 {119},
  month = 	 {13--18 Jul},
  publisher =    {PMLR},
}

@inproceedings{kossen2020structured,
title={Structured Object-Aware Physics Prediction for Video Modeling and Planning},
author={Jannik Kossen and Karl Stelzner and Marcel Hussing and Claas Voelcker and Kristian Kersting},
booktitle={International Conference on Learning Representations},
year={2020},
url={https://openreview.net/forum?id=B1e-kxSKDH}
}

@inproceedings{greff2019multi,
  title={Multi-object representation learning with iterative variational inference},
  author={Greff, Klaus and Kaufman, Rapha{\"e}l Lopez and Kabra, Rishabh and Watters, Nick and Burgess, Christopher and Zoran, Daniel and Matthey, Loic and Botvinick, Matthew and Lerchner, Alexander},
  booktitle={International conference on machine learning},
  pages={2424--2433},
  year={2019},
  organization={PMLR}
}

@misc{mendonca2021lexa,
  title     = {Discovering and Achieving Goals via World Models},
  author    = {Mendonca, Russell and Rybkin, Oleh and
               Daniilidis, Kostas and Hafner, Danijar and Pathak, Deepak},
  year      = {2021},
  booktitle = {NeurIPS}
}

@article{wang2021doin,
  author   = {Wang, Jiayu and Hu, Chuxiong and Wang, Yunan and Zhu, Yu},
  journal  = {IEEE Access},
  title    = {Dynamics Learning With Object-Centric Interaction Networks for Robot Manipulation},
  year     = {2021},
  volume   = {9},
  number   = {},
  pages    = {68277-68288},
  doi      = {10.1109/ACCESS.2021.3077117}
}

@inproceedings{daniel2026lpwm,
  title     = {Latent Particle World Models: Self-supervised Object-centric Stochastic Dynamics Modeling},
  author    = {Daniel, Tal and Qi, Carl and Haramati, Dan and Zadeh, Amir and Li, Chuan and Tamar, Aviv and Pathak, Deepak and Held, David},
  booktitle = {International Conference on Learning Representations},
  year      = {2026}
}

@article{nishimoto2025stica,
  title   = {Object-Centric World Models for Causality-Aware Reinforcement Learning},
  author  = {Nishimoto, Yosuke and Matsubara, Takashi},
  journal = {arXiv preprint arXiv:2511.14262},
  year    = {2025}
}

@inproceedings{feng2025fiocwm,
  title     = {Learning Interactive World Model for Object-Centric Reinforcement Learning},
  author    = {Feng, Fan and Lippe, Phillip and Magliacane, Sara},
  booktitle = {Advances in Neural Information Processing Systems (NeurIPS)},
  year      = {2025}
}

@inproceedings{zadaianchuk2021smorl,
  title     = {Self-Supervised Visual Reinforcement Learning with Object-Centric Representations},
  author    = {Andrii Zadaianchuk and Maximilian Seitzer and Georg Martius},
  booktitle = {International Conference on Learning Representations},
  year      = {2021},
  url       = {https://openreview.net/forum?id=xppLmXCbOw1}
}

@inproceedings{haramati2024ecrl,
  title     = {Entity-Centric Reinforcement Learning for Object Manipulation from Pixels},
  author    = {Dan Haramati and Tal Daniel and Aviv Tamar},
  booktitle = {The Twelfth International Conference on Learning Representations},
  year      = {2024},
  url       = {https://openreview.net/forum?id=uDxeSZ1wdI}
}

@inproceedings{qi2025ecdiffuser,
  title     = {{EC-Diffuser}: Multi-Object Manipulation via Entity-Centric Behavior Generation},
  author    = {Carl Qi and Dan Haramati and Tal Daniel and Aviv Tamar and Amy Zhang},
  booktitle = {The Thirteenth International Conference on Learning Representations},
  year      = {2025},
  url       = {https://openreview.net/forum?id=o3pJU5QCtv}
}

@inproceedings{zhang2025ocstorm,
  title={Object-Centric World Models from Few-Shot Annotations for Sample-Efficient Reinforcement Learning},
  author={Zhang, Weipu and Jelley, Adam and McInroe, Trevor and Storkey, Amos and Wang, Gang},
  booktitle={International Conference on Learning Representations},
  year={2026}
}

@inproceedings{wiedemer2023compositional,
  title     = {Compositional Generalization from First Principles},
  author    = {Wiedemer, Thadd{\"a}us and Mayilvahanan, Prasanna and Bethge, Matthias and Brendel, Wieland},
  booktitle = {Advances in Neural Information Processing Systems (NeurIPS)},
  year      = {2023}
}

@inproceedings{wiedemer2024provable,
  title     = {Provable Compositional Generalization for Object-Centric Learning},
  author    = {Wiedemer, Thadd{\"a}us and Brady, Jack and Panfilov, Alexander and Juhos, Attila and Bethge, Matthias and Brendel, Wieland},
  booktitle = {The Twelfth International Conference on Learning Representations (ICLR)},
  year      = {2024}
}

@inproceedings{lippl2025compositional,
  title     = {When Does Compositional Structure Yield Compositional Generalization? A Kernel Theory},
  author    = {Lippl, Samuel and Stachenfeld, Kim},
  booktitle = {The Thirteenth International Conference on Learning Representations (ICLR)},
  year      = {2025}
}

@inproceedings{locatello2019challenging,
  title={Challenging Common Assumptions in the Unsupervised Learning of Disentangled Representations},
  author={Locatello, Francesco and Bauer, Stefan and Lucic, Mario and R{\"a}tsch, Gunnar and Gelly, Sylvain and Sch{\"o}lkopf, Bernhard and Bachem, Olivier},
  booktitle={International Conference on Machine Learning},
  year={2019}
}

@inproceedings{vansteenkiste2019disentangled,
  title={Are Disentangled Representations Helpful for Abstract Visual Reasoning?},
  author={van Steenkiste, Sjoerd and Locatello, Francesco and Schmidhuber, J{\"u}rgen and Bachem, Olivier},
  booktitle={Advances in Neural Information Processing Systems},
  year={2019}
}

@article{ferraro2025when,
  title={When Object-Centric World Models Meet Policy Learning: From Pixels to Policies, and Where It Breaks},
  author={Ferraro, Stefano and Nakano, Akihiro and Suzuki, Masahiro and Matsuo, Yutaka},
  journal={arXiv preprint arXiv:2511.06136},
  year={2025}
}

@article{nazirjonov2026better,
  title={Better Slots, Better Worlds: Representation Quality \& Robustness in Object-Centric World Models},
  author={Nazirjonov, Shukrullo and Prasanna, Sai and Manasyan, Anna and Martius, Georg},
  journal={arXiv preprint arXiv:2608.12078},
  year={2026}
}

@inproceedings{mazzaglia2024genrl,
  title={{GenRL}: Multimodal-foundation world models for generalization in embodied agents},
  author={Mazzaglia, Pietro and Verbelen, Tim and Dhoedt, Bart and Courville, Aaron and Rajeswar, Sai},
  booktitle={Advances in Neural Information Processing Systems},
  year={2024}
}

@inproceedings{zhou2025dinowm,
  title={{DINO-WM}: World Models on Pre-trained Visual Features enable Zero-shot Planning},
  author={Zhou, Gaoyue and Pan, Hengkai and LeCun, Yann and Pinto, Lerrel},
  booktitle={International Conference on Machine Learning},
  year={2025}
}

@inproceedings{lachapelle2023additive,
  title={Additive Decoders for Latent Variables Identification and Cartesian-Product Extrapolation},
  author={Lachapelle, S{\'e}bastien and Mahajan, Divyat and Mitliagkas, Ioannis and Lacoste-Julien, Simon},
  booktitle={Advances in Neural Information Processing Systems},
  year={2023}
}

@inproceedings{montero2021role,
  title={The Role of Disentanglement in Generalisation},
  author={Montero, Milton Llera and Ludwig, Casimir JH and Costa, Rui Ponte and Malhotra, Gaurav and Bowers, Jeffrey},
  booktitle={International Conference on Learning Representations},
  year={2021}
}

@inproceedings{schott2022visual,
  title={Visual Representation Learning Does Not Generalize Strongly Within the Same Domain},
  author={Schott, Lukas and von K{\"u}gelgen, Julius and Tr{\"a}uble, Frederik and Gehler, Peter and Russell, Chris and Bethge, Matthias and Sch{\"o}lkopf, Bernhard and Locatello, Francesco and Brendel, Wieland},
  booktitle={International Conference on Learning Representations},
  year={2022}
}

@inproceedings{higgins2017darla,
  title={{DARLA}: Improving Zero-Shot Transfer in Reinforcement Learning},
  author={Higgins, Irina and Pal, Arka and Rusu, Andrei and Matthey, Loic and Burgess, Christopher and Pritzel, Alexander and Botvinick, Matthew and Blundell, Charles and Lerchner, Alexander},
  booktitle={International Conference on Machine Learning},
  year={2017}
}

@inproceedings{brady2023provably,
  title={Provably Learning Object-Centric Representations},
  author={Brady, Jack and Zimmermann, Roland S. and Sharma, Yash and Sch{\"o}lkopf, Bernhard and von K{\"u}gelgen, Julius and Brendel, Wieland},
  booktitle={International Conference on Machine Learning},
  year={2023}
}

@inproceedings{zhang20263ddlp,
  title={3D-DLP: Self-supervised 3D Object-centric Scene Representation Learning},
  author={Zhang, Ellina and Iyengar, Madhavan and Zadeh, Amir and Li, Chuan and Held, David and Pathak, Deepak and Daniel, Tal},
  booktitle={Proceedings of the International Conference on Machine Learning (ICML)},
  year={2026}
}

@article{he2026particlesplat,
  title={ParticleSplat: Self-supervised Object-centric Latent Particle Splatting},
  author={He, Lyuxing and Guo, Daniel and Terveen, Elizabeth and Pathak, Deepak and Held, David and Daniel, Tal},
  journal={arXiv preprint arXiv:2609.19463},
  year={2026}
}
\bibliographystyle{iclr2027_conference}

\newpage
\appendix
\raggedbottom
\section{Extended Related Work}
\label{app:related}

Table~\ref{tab:particle_taxonomy} situates \OurMethod{} relative to the models discussed in
Section~\ref{sec:related}. Factorized per-entity codes (SCALOR~\citep{jiang2020scalor},
G-SWM~\citep{lin2020improving}, \citet{nakano2023interactionbased}, DLP and
DDLP~\citep{daniel2022dlp,daniel2024ddlp}) have been used with model-free goal-conditioned
RL~\citep{zadaianchuk2021smorl,haramati2024ecrl}, behaviour generation from
demonstrations~\citep{qi2025ecdiffuser}, and goal-conditioned imitation~\citep{daniel2026lpwm}.
To our knowledge, \OurMethod{} is the first to put this type of representation inside an
action-conditioned world model trained with online RL. That combination is what lets us study the
representation format while the policy is learning. Transformer-based latent world
models~\citep{robine2023transformerbased,chen2022transdreamer,meo2025masked} instead retain the
holistic state used by the methods in Section~\ref{sec:related}.

\begin{table}[htbp]
    \centering\small
    \setlength{\tabcolsep}{2.5pt}\renewcommand{\arraystretch}{1.1}
    \begin{tabular}{l l c c l l}
        \toprule
        \textbf{Model} & \textbf{Entities} & \textbf{Named attr.} & \textbf{Act.-cond.}
            & \textbf{Behaviour} & \textbf{Task given as} \\
        \midrule
        DreamerV3~\citep{hafner2023dreamer3}   & --        & --         & \checkmark & online RL   & reward \\
        TD-MPC2~\citep{hansen2024tdmpc2}       & --        & --         & \checkmark & online RL   & reward \\
        DINO-WM~\citep{zhou2025dinowm}         & --        & --         & \checkmark & planning    & goal image \\
        GenRL~\citep{mazzaglia2024genrl}       & --        & --         & \checkmark & imagination & language, video \\
        SOLD~\citep{mosbach2025sold}           & slots     & --         & \checkmark & online RL   & reward \\
        SMORL~\citep{zadaianchuk2021smorl}     & objects   & \checkmark & --         & online RL   & goal image \\
        ECRL~\citep{haramati2024ecrl}          & particles & \checkmark & --         & online RL   & goal image \\
        EC-Diffuser~\citep{qi2025ecdiffuser}   & particles & \checkmark & --         & imitation   & goal image \\
        DDLP~\citep{daniel2024ddlp}            & particles & \checkmark & --         & --          & -- \\
        LPWM~\citep{daniel2026lpwm}            & particles & \checkmark & \checkmark & imitation   & image, language \\
        \textbf{\OurMethod{} (ours)}           & particles & \checkmark & \checkmark & online RL   & reward, objective \\
        \bottomrule
    \end{tabular}
    \caption[Positioning of COMB]{Positioning of \OurMethod{}. \emph{Named attr.}: each entity carries
    explicit position, scale and appearance coordinates. \emph{Act.-cond.}: a dynamics model
    conditioned on actions (SMORL and ECRL are model-free). \emph{Behaviour}: how behaviour is learned. DINO-WM and GenRL learn from offline data.
    \OurMethod{} is the only entry combining named per-entity attributes with an action-conditioned
    world model and online RL; its named coordinates also let a task be given as a written objective
    instead of a reward (Appendix~\ref{sec:exp_mppi}).}
    \label{tab:particle_taxonomy}
\end{table}

\paragraph{Measuring rather than switching.} Related work measures representational structure
without retraining, for example with linear probes and disentanglement metrics
~\citep{dittadi2022generalization}. Work on compositional generalization instead emphasizes the
\emph{coverage} of attribute combinations~\citep{wiedemer2023compositional,wiedemer2024provable,lippl2025compositional}.
Our setting adds a different kind of control: an invertible family of maps that keeps the information
fixed while changing the representation format continuously. We can therefore vary the amount of
entanglement rather than switch between two discrete representations.

\section{Environments}
\label{app:envs}

\begin{figure}[htbp]
    \centering
    \includegraphics[width=0.6\linewidth]{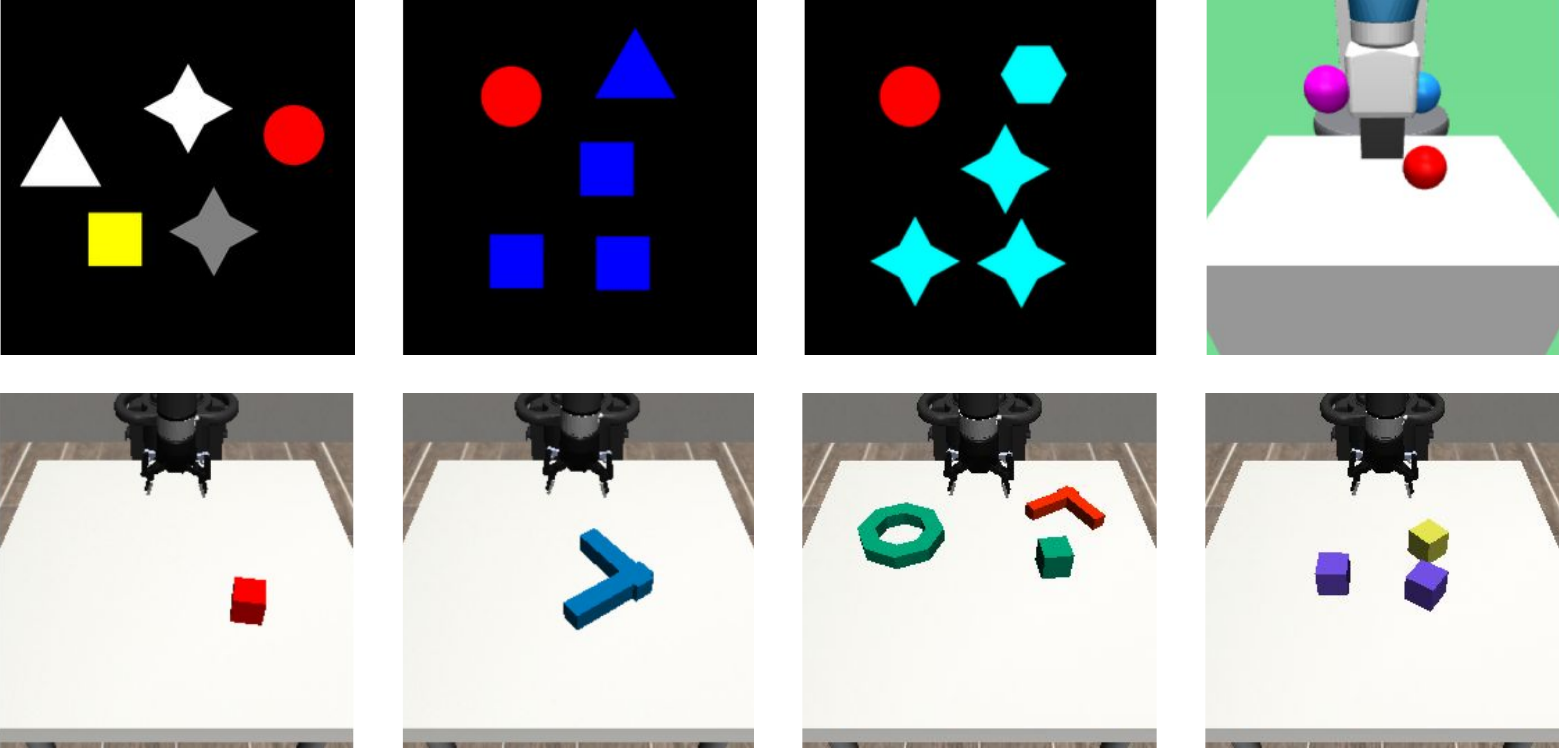}
    \caption[Overview of all environments]{Overview of all environments used in our experiments. Top (left to right): OCRL-Reach, OCRL-OOO, OCRL-OOO-Hard, MOF-Reach. Bottom (left to right): GA-Cube, GA-ShapeColor, GA-Distractor, GA-OOO.}
    \label{fig:envs}
\end{figure}

\subsection{OCRL}
\label{app:ocrl}
The OCRL suite~\citep{yoon2023investigation} renders 2D scenes of coloured shapes that a circular
agent moves between with discrete actions; reward is sparse and paid on contact with the target.
\emph{OCRL-Reach} asks the agent to touch a target square, with the position $\times$ colour split
described below. \emph{OCRL-OOO} and \emph{OCRL-OOO-Hard} ask for the object that differs from the
others in one attribute, over $2$ colours $\times$ $2$ shapes and $5$ colours $\times$ $5$ shapes
respectively; OOO-Hard holds out $6$ of its $25$ (shape, colour) combinations.

\paragraph{Position $\times$ colour split of OCRL-Reach.} The target is always a square, coloured
blue, green, yellow or pink, and spawned in one of the four arena quadrants. Each episode therefore
corresponds to one cell of a $4\times4$ (colour, quadrant) grid. The three distractors are white or
grey triangles and four-pointed stars, so their appearance pool is disjoint from that of the target.
The held-out cells form the diagonal, with one held-out cell for each colour and each quadrant. We
use two training sets, both satisfying the chain condition in Proposition~\ref{prop:factor}: all
$12$ off-diagonal cells, and a $7$-cell subset that forms the minimal chain ($P{+}F{-}1$). Table~\ref{tab:ood_compgen}
uses the $12$-cell split; every model is trained end to end from scratch and never observes a held-out
cell. The dose experiments in Section~\ref{sec:exp_dose} use the $7$-cell split and freeze a
representation pretrained only on those in-distribution cells. The actor, critic, and reward head of
each dose arm are then trained from scratch on the same $7$ cells.

\subsection{Generalization Arena}
\label{app:ga}
We extend the Robosuite Lift environment~\citep{Zhu2020Robosuite} to support multiple object types.
Each object is parameterized by shape, colour, size and \emph{spawn region}: shapes are cube, ring and
L-profile, colours come from a palette each variant specifies below, and spawn regions are halves or
quadrants of a $0.4{\times}0.4$\,m area of the table, or all of it. Size is fixed in every task we
report. At each episode an object combination is drawn from a predefined set, so held-out
combinations can cross appearance with appearance (shape $\times$ colour) or appearance with
position (colour $\times$ spawn region). Reward is the dense, staged reward of the Lift task
(reaching, grasping, lifting) and is highest when the object is grasped and lifted off the table.

\begin{figure}[htbp]
    \centering
    \includegraphics[width=\linewidth]{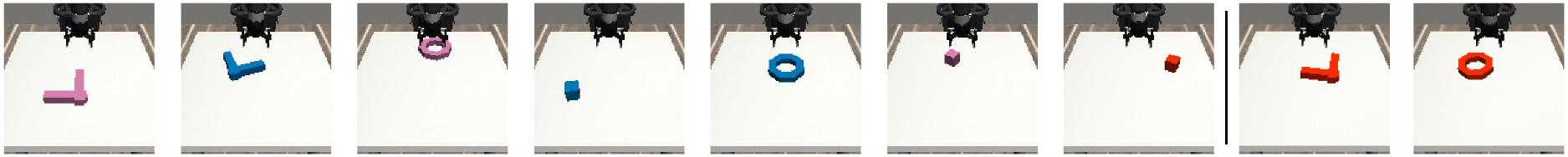}
    \caption[GA-ShapeColor combinations]{The shape--colour combinations of GA-ShapeColor: the $7$
    seen in training (left) and the $2$ held out for evaluation (right).}
    \label{fig:env_combs}
\end{figure}

\paragraph{Task variants and splits.} \emph{GA-Cube} contains a single red or blue cube spawned
in one of four quadrants of the spawn area. The $2\times4$ (colour, quadrant) grid has two held-out
cells, red top-left and blue bottom-right; the remaining six are used for training. Every quadrant
appears with at least one colour, and the two colours overlap on seen quadrants, so the training graph
satisfies the chain condition of Proposition~\ref{prop:factor}, with one extra cell beyond the
minimum $P{+}F{-}1{=}5$. \emph{GA-ShapeColor} draws the single scene object from the $3\times3$ grid
of three shapes and red, blue, and pink. Seven combinations are seen in training and two are held out
for evaluation (Figure~\ref{fig:env_combs}). \emph{GA-Distractor} adds two visually distinct
objects to the lift task. The target cube uses four colours (3 ID, 1 OOD); distractors are resampled
each episode from a disjoint pool of 4 colours $\times$ 3 non-cube shapes, so their distribution is
not itself part of the generalization split. In \emph{GA-OOO}, colour identity is replaced by
continuous HSV hue at fixed saturation and value. Three same-size cubes are recoloured each episode,
with one differing from the other two. A contiguous hue band is excluded from training and appears in
every OOD episode, either as the odd colour or as the shared colour. Memorizing a target colour is
therefore insufficient; the policy must use the relation between the objects.

\section{Implementation Details}
\label{app:implementation}

\subsection{DDLP Modules and Inductive Biases}
\label{app:ddlp}

For a given observation $\vx_t$, DDLP~\citep{daniel2024ddlp} is composed of the following modules:
\begin{equation}
    \begin{aligned}
        \text{Image encoder:}     \quad  & \vz_t^{1:K} \sim e_{\phi}\!\left(\vz_t^{1:K} \mid \vx_t\right),                                   \\
        \text{Image decoder:}     \quad  & \hat{\vx}_t \sim d_{\phi}\!\left(\hat{\vx}_t \mid \vz_t^{1:K}\right),                             \\
        \text{Dynamics predictor:} \quad & \vh_{t+1}^{0:K} = f_{\phi}\!\left(\vz_{0:t}^{0:K}\right),                                         \\
        \text{Particle decoder:}  \quad  & \hat{\vz}_{t+1}^{0:K} \sim d^{p}_{\phi}\!\left(\hat{\vz}_{t+1}^{0:K} \mid \vh_{t+1}^{0:K}\right),
    \end{aligned}
    \label{eq:ddlp_modules}
\end{equation}
trained by optimizing a modified evidence lower bound (ELBO) built on the Chamfer distance between
predicted and encoded particles. Three architectural components produce the particle structure of
Eq.~\ref{eq:particle} without attribute supervision: a spatial-softmax module over convolutional
feature maps localizes each particle ($\vz_p$); a spatial transformer crops a glimpse around that
position at the inferred scale ($\vz_s$), which a convolutional encoder compresses into the appearance
features ($\vz_f$); and a second spatial transformer stitches the decoded glimpses back onto the
canvas, with depth ($\vz_d$) and visibility ($\vz_v$) governing layering and alpha-compositing over
the background. The dynamics predictor, a Particle Interaction Transformer (PINT), predicts the
particles forward, which is what lets the world model imagine the consequences of action sequences in
latent space.

\subsection{\OurMethod{} Architecture} \label{app:comb_arch}

\paragraph{Perceptual backbone.}
The DLP encoder processes $64{\times}64$ RGB observations using a convolutional backbone with
channel widths $[32, 64, 128]$ for foreground glimpses and $[16, 32, 64]$ for the background. We
use $K{=}4$ foreground particle slots plus one dedicated background slot, for a total of $N{=}5$
particles per timestep. Each particle carries an appearance feature of dimension $F{=}12$, a 2D
position $z_p\in\mathbb{R}^2$, a 2D scale logit $z_s\in\mathbb{R}^2$, a scalar depth logit
$z_d\in\mathbb{R}$, and a scalar visibility score $z_v\in[0,1]$. Glimpses are extracted at patch
resolution $8{\times}8$ pixels with anchor scale $a_s{=}0.25$. The top-$k{=}3$ most activated
encoder positions initialize the prior particle proposals. A variance-based slot ranking
heuristic~\citep{daniel2024ddlp} is used to recycle inactive slots, with non-maximum suppression of
radius $\delta{=}0.125$ to prevent duplicate detections.

\paragraph{Input token construction.}
Before entering the policy heads, each particle's raw attributes are assembled into a unified token
following Eq.~\ref{eq:particle_token}:
\begin{equation}
    p_t^k =
    \bigl[z_{p,t}^k,\;
        \sigma(z_{s,t}^k),\;
        z_{v,t}^k,\;
        \sigma(z_{d,t}^k),\;
        z_{f,t}^k\bigr]
    \in \mathbb{R}^{d_p},
    \label{eq:particle_token}
\end{equation}
where $\sigma(\cdot)$ is the element-wise sigmoid, so the scale and depth
logits are bounded to $(0,1)$.  With $F{=}12$, each token has dimension
$d_p = 2{+}2{+}1{+}1{+}12 = 18$.  For the actor and critic aggregators,
the visibility score $z_{v,t}^k$ is additionally extracted from
Eq.~\ref{eq:particle_token} before projection and used to build a
key-padding mask: particles with $z_{v,t}^k < \epsilon{=}0.1$ are masked from
all attention operations, so the effective per-particle projection dimension is
$d_p^{\text{eff}} = 17$.  The reward head receives the full 18-dimensional
token without masking.

\paragraph{Per-suite token geometry.} The figures above describe the GA configuration, used on
GA-Cube. Token shape is a per-suite hyperparameter, and because the coupling flow splits each token in
half (Section~\ref{sec:dial}) it sets the width $d$ the mixer acts on, so we state the geometry of
every suite the dial is run on: \textbf{GA-Cube} has $d_p{=}18$ (split $d{=}9$),
\textbf{OCRL-Reach} and \textbf{OCRL-OOO-Hard} use $K{=}12$, $d_p{=}10$ (split $d{=}5$, with
$F{=}4$), and \textbf{MOF-Reach} $K{=}10$, $d_p{=}14$ (split $d{=}7$, with $F{=}8$). \emph{The same
$\lambda$ therefore realizes a different $\dose$ on each suite}, which is why every dose reported
for a suite is measured on that suite's own token cache rather than transferred.

\paragraph{Action-conditioned dynamics predictor.}
PINT has $6$ causal self-attention layers with $8$ heads and model dimension $256$. Relative
Positional Biases
(RPB) encode temporal ordering along the context window. Actions are incorporated by concatenating
the action vector to each particle token before the first PINT layer.

\paragraph{Particle aggregator.}
The EIT aggregator architecture is described in detail in Appendix~\ref{app:eit}. The actor and
critic each instantiate an \emph{independent} aggregator with $n_{\text{SA}}{=}1$ self-attention
layer, $8$ heads, embedding dimension $d_m{=}64$, FFN width $d_h{=}256$, output dimension
$d_\text{out}{=}256$, and $n_q{=}2$ learned readout queries. The reward head uses the same hidden
dimensions but $n_{\text{SA}}{=}2$ and $n_q{=}1$. The three aggregators share no parameters; the
representation they read is protected from reward learning by the stop-gradient of
Eq.~\ref{eq:reward_sg} (Appendix~\ref{app:stopgrad}).

A summary of all architectural hyperparameters is given in Table~\ref{tab:arch_hparams}.

\begin{table}[htbp]
    \centering
    \caption{Architectural hyperparameters of \OurMethod{} (GA configuration; per-suite token geometry in the text).}
    \label{tab:arch_hparams}
    \renewcommand{\arraystretch}{1.15}
    \begin{tabular}{lc}
        \toprule
        \textbf{Hyperparameter}           & \textbf{Value}              \\
        \midrule
        \multicolumn{2}{l}{\textit{Perceptual backbone (DLP)}}          \\
        Image resolution                  & $64{\times}64$ RGB          \\
        Foreground particle slots $K$     & 4                           \\
        Background slot                   & 1                           \\
        Appearance feature dim $F$        & 12                          \\
        Particle token dim $d_p$          & 18                          \\
        Foreground encoder channels       & $[32,\,64,\,128]$           \\
        Background encoder channels       & $[16,\,32,\,64]$            \\
        Patch size                        & $8{\times}8$                \\
        Anchor scale $a_s$                & 0.25                        \\
        Top-$k$ prior proposals           & 3                           \\
        NMS radius $\delta$               & 0.125                       \\
        \midrule
        \multicolumn{2}{l}{\textit{Dynamics predictor (PINT)}}          \\
        Layers                            & 6                           \\
        Attention heads                   & 8                           \\
        Model dimension                   & 256                         \\
        Positional bias                   & RPB                         \\
        Action conditioning               & token concatenation         \\
        \midrule
        \multicolumn{2}{l}{\textit{EIT aggregator: actor \& critic}}    \\
        Self-attn layers $n_\text{SA}$    & 1                           \\
        Heads                             & 8                           \\
        Embedding dim $d_m$               & 64                          \\
        FFN width $d_h$                   & 256                         \\
        Output dim $d_\text{out}$         & 256                         \\
        Readout queries $n_q$             & 2                           \\
        Skip connection                   & No                          \\
        Slot masking threshold $\epsilon$ & 0.1                         \\
        \midrule
        \multicolumn{2}{l}{\textit{EIT aggregator: reward head}}        \\
        Self-attn layers $n_\text{SA}$    & 2                           \\
        Heads                             & 8                           \\
        Embedding dim $d_m$               & 64                          \\
        FFN width $d_h$                   & 256                         \\
        Output dim $d_\text{out}$         & 256                         \\
        Readout queries $n_q$             & 1                           \\
        Skip connection                   & Yes (gated)                 \\
        \bottomrule
    \end{tabular}
\end{table}

\subsection{EIT Aggregator}
\label{app:eit}

\begin{figure}[htbp]
    \centering
    \includegraphics[width=0.66\linewidth]{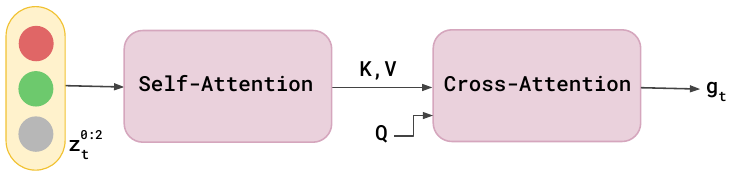}
    \caption{The EIT aggregator: self-attention over the particle tokens, then cross-attention from
    learned readout queries.}
    \label{fig:eit_arch}
\end{figure}

The Entity Interaction Transformer (EIT) aggregator~\citep{haramati2024ecrl} maps an unordered set of
particle tokens to a fixed-size summary $\mathbf{g}_t\in\mathbb{R}^{d_\text{out}}$ consumed by a
downstream head (Figure~\ref{fig:eit_arch}). Its first operation is a shared linear projection of
each token of Eq.~\ref{eq:particle_token},
\begin{equation}
    h_t^k = W_\text{proj}\, p_t^k + b_\text{proj} \in \mathbb{R}^{d_m},
\end{equation}
the layer that absorbs any linear scramble of the tokens (Section~\ref{sec:dial}). For the actor and
critic the visibility score is removed first, so $W_\text{proj}\in\mathbb{R}^{d_m\times17}$; for the
reward head $W_\text{proj}\in\mathbb{R}^{d_m\times18}$. \emph{Stage 1} applies $n_\text{SA}$ pre-norm
transformer blocks (multi-head self-attention followed by a three-layer ReLU feed-forward network of
width $d_h$) with no positional encoding, so it is permutation-equivariant and each output encodes a
particle's relations to the other visible particles; particles with $z_v^k<\epsilon$ are excluded by a
key-padding mask. \emph{Stage 2} pools the set with $n_q$ learned readout queries (initialized with
Gaussian noise, $\sigma{=}0.02$) through one cross-attention block; the queries take no part in
Stage 1. The $n_q$ readouts are flattened, layer-normalized and passed through a two-layer ReLU MLP to
give $\mathbf{g}_t$. For the reward head, a gated skip connection adds a mean-pooled projection of the
raw tokens, which gives a stable gradient path early in training.

\subsection{Why the Reward Gradient Is Stopped}
\label{app:stopgrad}

Section~\ref{sec:method} stops the reward gradient at the aggregator input
(Eq.~\ref{eq:reward_sg}). We explain that choice here; we do not ablate it.

The rewards of our tasks are functions of relations between entities: the distance from the agent or
gripper to its target, and on GA whether the gripper holds the cube and how high it lifts it. A
reward head that reads a set of particles must combine at least two tokens to predict such a
quantity, which in \OurMethod{} is the job of the aggregator's attention. If the reward loss also
trained the encoder, it would open an easier route: writing the relation into a single particle, for
instance letting the gripper's particle carry the cube's offset from it, so that one token predicts
the reward on its own. That route runs against the property this paper studies. A particle that
carries information about two objects is no longer a sum of one entity's attributes: a change to one
object then moves the token of another, and the localization of Section~\ref{sec:theory}, by which an
unseen attribute value perturbs only its own coordinates, no longer holds across entities.

With the stop-gradient, the encoder and the dynamics predictor are trained only by reconstruction
and prediction (Appendix~\ref{app:training}), nothing rewards a particle for describing more than its
own entity, and every computation across entities is confined to the aggregator, at whose input the
dial of Section~\ref{sec:dial} intervenes. The architecture names the coordinates, but the binding of
each particle to one entity is something training has to protect. We did not train a variant in which
the reward gradient reaches the encoder, so how much erosion the stop-gradient prevents is untested;
such a variant would manipulate format from inside training, complementary to the dial, which
manipulates it after the encoder is frozen.

\subsection{Training Details}
\label{app:training}

Table~\ref{tab:training_hparams} summarizes training hyperparameters for all methods. All models
are trained on $64{\times}64$ RGB observations with action repeat 2 and a replay buffer of
500\,k transitions. World model and policy updates are performed every 5 environment steps.

\paragraph{Imagination-based policy training.}
Policy optimization uses $S{=}8$ stride starting positions per sequence, yielding
$B{\times}S = 64{\times}8 = 512$ parallel imagined rollouts per imagination call over a horizon of
$H{=}10$ steps. Starting offsets are sampled independently at random per batch element and stride,
rather than a fixed offset shared across the
batch. The actor and critic are updated for $E{=}1$ epoch per imagination call.

\paragraph{Loss coefficients.}
The DLP ELBO is trained with reconstruction weight $\beta_\text{rec}{=}1.0$, KL weight
$\beta_\text{KL}{=}0.1$ (encoder--prior KL balance $\kappa{=}0.001$), dynamics prediction weight
$\beta_\text{dyn}{=}1.0$ (dynamics KL balance $\kappa_\text{dyn}{=}0.5$), and reward weight
$\beta_\text{rw}{=}1.0$. Because of the stop-gradient of Eq.~\ref{eq:reward_sg}, no reward gradient
reaches the encoder or the dynamics predictor (Appendix~\ref{app:stopgrad}).

\begin{table}[htbp]
    \centering
    \caption{Training hyperparameters.}
    \label{tab:training_hparams}
    \renewcommand{\arraystretch}{1.15}
    \begin{tabular}{lcccc}
        \toprule
        \textbf{Hyperparameter}               & \textbf{\OurMethod{}} & \textbf{DreamerV3} & \textbf{TD-MPC2}    & \textbf{SOLD}      \\
        \midrule
        \multicolumn{5}{l}{\textit{Optimization}}                                                                            \\
        Batch size                           & 64                    & 64                 & 256$^\dagger$       & 64                 \\
        Sequence length                      & 15                    & 15                 & --                  & 15                 \\
        Imagination horizon $H$              & 10                    & 10                 & 5$^\dagger$         & 10                 \\
        Updates per 5 env.\ steps            & 1                     & 1                  & 1                   & 1                  \\
        Imagined strides $S$                 & 8                     & --                 & --                  & --                 \\
        Policy update epochs $E$             & 1                     & 1                  & --                  & 1                  \\
        \midrule
        \multicolumn{5}{l}{\textit{Optimizers \& learning rates}}                                                            \\
        Actor LR                             & $10^{-4}$    & $3{\times}10^{-5}$ & $10^{-4}$$^\dagger$ & $3{\times}10^{-5}$ \\
        Critic LR                            & $10^{-4}$    & $3{\times}10^{-5}$ & $10^{-4}$$^\dagger$ & $10^{-4}$          \\
        World model LR                       & $2{\times}10^{-4}$    & $10^{-4}$          & $10^{-4}$$^\dagger$ & $10^{-4}$          \\
        All optimizers                       & Adam                  & Adam               & Adam                & Adam               \\
        \midrule
        \multicolumn{5}{l}{\textit{Reward and returns}}                                                                      \\
        Discount $\gamma$                    & 0.99                  & 0.99               & 0.99$^\dagger$      & 0.99               \\
        $\lambda$-return                     & 0.95                  & 0.95               & --                  & 0.95               \\
        Slow-target update                   & 100 steps             & 100 steps          & --                  & 100 steps          \\
        Entropy bonus $\alpha$               & 0.005                 & --                 & --                  & --                 \\
        Actor gradient estimator             & dyn.\ backprop.        & dyn.\ backprop.    & --                  & dyn.\ backprop.    \\
        \midrule
        \multicolumn{5}{l}{\textit{\OurMethod{}-specific loss weights}}                                                     \\
        $\beta_\text{rec}$                   & 1.0                   & --                 & --                  & --                 \\
        $\beta_\text{KL}$                    & 0.1                   & --                 & --                  & --                 \\
        $\beta_\text{dyn}$                   & 1.0                   & --                 & --                  & --                 \\
        $\beta_\text{rw}$                    & 1.0                   & --                 & --                  & --                 \\
        KL balance $\kappa$                  & 0.001                 & --                 & --                  & --                 \\
        Dyn.\ KL balance $\kappa_\text{dyn}$ & 0.5                   & --                 & --                  & --                 \\
        \bottomrule
        \multicolumn{5}{l}{$^\dagger$ Default TD-MPC2 value for \texttt{model\_size=12}.}
    \end{tabular}
\end{table}

\paragraph{Online MPPI planner.}
\label{app:mppi}
Action selection, both during data collection and at evaluation, is performed by the TD-MPC2-style
planner of Section~\ref{sec:method},
which scores rollouts with the learned reward head and a bootstrapped slow-target critic value.
This \emph{differs} from the zero-shot latent-MPPI planner evaluated in
Appendix~\ref{sec:exp_mppi}, which is reward-free and purely analytical. The parameters in Table~\ref{tab:mppi_hparams} are
shared by every dosing arm and every suite. On the discrete actions of OCRL the proposal is a
categorical distribution sampled with the Gumbel-max trick, so the action standard deviation and
bounds apply to the continuous suites only.

\begin{table}[htbp]
    \centering
    \caption{Online MPPI planner hyperparameters (training \& evaluation action selection).}
    \label{tab:mppi_hparams}
    \renewcommand{\arraystretch}{1.15}
    \begin{tabular}{lc}
        \toprule
        \textbf{Hyperparameter}    & \textbf{Value} \\
        \midrule
        Planning horizon           & 3              \\
        Candidate sequences        & 64             \\
        Policy-seeded trajectories & 8              \\
        Refinement iterations      & 3              \\
        Elites                     & 16             \\
        Temperature $\tau$         & 0.5            \\
        Action std range           & $[0.05,\;1.0]$ \\
        Action bounds              & $[-1.0,\;1.0]$ \\
        \bottomrule
    \end{tabular}
\end{table}

\subsection{Baseline Configurations}
\label{app:baselines}

\paragraph{DreamerV3.}
We use the DreamerV3 implementation of~\citet{hafner2023dreamer3} with the reduced-capacity
\texttt{small} configuration, sized to a parameter count comparable to \OurMethod{}'s. The RSSM
uses a deterministic recurrent state of dimension 1184, stochastic discrete latents with
$24{\times}24$ categories, and a GRU hidden size of 256. The CNN image encoder has depth 24 with
kernel sequence $[4,4,4,4]$ and the CNN decoder uses $[5,5,6,6]$; both use layer normalization. The
actor and critic are three-layer MLPs with 448 units per layer. The world model is trained
end to end with an image decoder and a reward head. The actor gradient
estimator is the straight-through dynamics gradient. Optimizers are Adam with learning rate
$3{\times}10^{-5}$ for actor and critic and $10^{-4}$ for the world model.

\paragraph{TD-MPC2.}
We use the official TD-MPC2 implementation of~\citet{hansen2024tdmpc2} with
\texttt{model\_size=12} (approximately 12\,M parameters), operating on $64{\times}64$ RGB
observations. All other hyperparameters follow the default configuration of the public repository.

\paragraph{SOLD.}
We use the authors' official implementation of SOLD~\citep{mosbach2025sold}, an object-centric
world model designed independently of this work: Slot-Attention perception over image tokens, action-conditioned latent dynamics in slot
space, and reward, actor and critic heads that aggregate the slots and are trained in
imagination. It separates the scene into entities, but each slot is an unstructured embedding rather
than a set of named per-attribute coordinates, so it is object-centric but not factorized. We match its parameter budget to \OurMethod{} and train it on the same
$64{\times}64$ RGB observations, update cadence, and replay budget as all other methods.

\section{Theory: Proofs, a Graded Bound, and the Offline Test}
\label{app:theory}

We prove Proposition~\ref{prop:factor} here, then examine how its guarantee changes between the
linear and fully nonlinear cases. We also give the complete protocol for the offline test in
Section~\ref{sec:exp_offline}, including the within-attribute control.

\paragraph{Setup.} Position takes values $p\in\{1,\dots,P\}$ and appearance $f\in\{1,\dots,F\}$. The
factorized code is $z(p,f)=e_p+c_f$ (Eq.~\ref{eq:factorized}) and a readout is $h(z)=w^\top z+b$. To
state the chain condition, draw a graph with one node for each position value, one node for each
appearance value, and an edge for each seen combination $(p,f)\in\mathcal{S}$. The condition is that
this graph is connected. A connected graph on $P{+}F$ nodes has at least $P{+}F{-}1$ edges, and any
spanning tree has exactly that many.

\paragraph{Proof of (a).} Take two readouts that agree on $\mathcal{S}$ and call their difference
$\delta$. On the factorized code it splits as $\delta(p,f)=u_p+v_f$, with $u_p=\Delta w^\top e_p+\Delta b$ and
$v_f=\Delta w^\top c_f$. Agreement on a seen combination means $u_p=-v_f$ for that pair, so each edge
of the graph fixes one endpoint's value from the other. On a connected graph this forces $u_p=t$ for
every $p$ and $v_f=-t$ for every $f$, for a single constant $t$. Hence $\delta(p,f)=0$ for all $P{\times}F$
combinations. Equivalently, every unseen combination is reached by applying
Eq.~\ref{eq:parallelogram} repeatedly along the chain. No condition on the token dimension is needed.

\paragraph{Proof of (b).} Let $\psi(z)=Mz+m$ with $M$ invertible. Then
$w^\top\psi(z)+b=(M^\top w)^\top z+(w^\top m+b)$, and as $(w,b)$ ranges over all readouts, so does
$(M^\top w,\;w^\top m+b)$. Readouts of $\psi(z)$ are exactly the readouts of $z$, so part~(a) applies
unchanged, whatever the conditioning of $M$. The same substitution works for any head whose first
layer is a trainable linear map, which is why part~(b) covers our transformer heads: the set of
functions they can compute does not change, although a badly conditioned $M$ can still slow
optimization.

\paragraph{Proof of (c).} Suppose the $P{\times}F$ scrambled codes, each extended with a constant
entry $1$, are linearly independent, which is possible once the token dimension is at least $PF$.
Then for any target values on the grid some readout hits them exactly. Choose two sets of values that
coincide on $\mathcal{S}$ and differ arbitrarily everywhere else: both are realized, so agreement on
$\mathcal{S}$ says nothing about the rest, and only seeing every combination does. This is the
extreme case. Our tokens have fewer dimensions than grid cells and our mixers are far from generic,
which is why we measure $\dose$ rather than assume either end.

\paragraph{Between the two ends: a graded bound.} Write any mixer as its best affine fit plus a
residual, $\psi(z)=Mz+m+r(z)$, and let $\varepsilon=\max_{(p,f)}\lVert r(z(p,f))\rVert$ be the largest
residual on the grid. Bound the readout weights, $\lVert w\rVert\le\rho$, as weight decay and early
stopping do in practice. For two readouts that agree on $\mathcal{S}$, split their difference as
$\delta=\delta_{\mathrm{lin}}+\delta_{\mathrm{res}}$. The affine part gives $\delta_{\mathrm{lin}}$,
which is additive in
$(p,f)$ exactly as in part~(a), and the residual part satisfies $\lvert \delta_{\mathrm{res}}\rvert\le
2\rho\varepsilon$ everywhere. On seen combinations $\delta=0$, so $\lvert \delta_{\mathrm{lin}}\rvert\le
2\rho\varepsilon$ there. Any unseen combination is joined to the seen ones by a path of at most
$P{+}F{-}1$ edges, and adding and subtracting the additive values along that path bounds
$\lvert \delta_{\mathrm{lin}}\rvert$ by $(P{+}F{-}1)\,2\rho\varepsilon$. Together,
\begin{equation}
\big|\delta(p^\star,f^\star)\big|\;\le\;2\,(P{+}F)\,\rho\,\varepsilon .
\label{eq:graded_bound}
\end{equation}
The bound is zero when the residual is zero, which recovers part~(b), and grows only in proportion
to the residual, so small departures from linearity allow only small disagreement on unseen
combinations. The dose of Eq.~\ref{eq:dose} summarizes the same residual as a share of variance
rather than as its maximum, so we do not claim an exact relation between $\dose$ and $\varepsilon$;
the claim we test is that cost rises with $\dose$.

\paragraph{The offline test: protocol.} We use the active particle tokens (visibility above $0.1$) of
$12$ OCRL-OOO-Hard episodes, encoded by the frozen $100$k-step \OurMethod{} snapshot, and standardize
every coordinate. The position block is $\vz_p$ ($2$ dimensions) and the appearance
block is $\vz_f$ ($4$ dimensions on this suite); scale, depth and visibility belong to neither. Each
block's leading principal component is cut at its quartiles, giving $P{=}F{=}4$ levels and $16$
combinations. For each seed we hold out $4$ combinations at random, redrawing until the remaining
$12$ satisfy the chain condition, and set the target to $y=w_p^\top\vz_p+w_f^\top\vz_f$ with fresh
Gaussian weights, standardized. The target is additive by construction, so any failure to recover
held-out combinations comes from the representation, not the target. Mixers are the coupling flow of
Section~\ref{sec:dial}, calibrated on the same tokens, and the placebo is a random orthogonal map.
Each dose is measured with the affine fit of Eq.~\ref{eq:dose}; at the level of single tokens that
fit has few regressors against many rows, so it does not overfit. The linear head is ridge regression
with penalty $10^{-6}n$; the MLP head has two hidden layers of $256$ GELU units, trained with Adam
(learning rate $3{\times}10^{-3}$, $400$ epochs, cosine schedule). We report excess risk
$\mathrm{MSE}/\mathrm{Var}(y)$, averaged over $5$ seeds.

\begin{table}[htbp]
    \centering\small
    \setlength{\tabcolsep}{6pt}\renewcommand{\arraystretch}{1.1}
    \begin{tabular}{l c cc cc}
        \toprule
        & & \multicolumn{2}{c}{\textbf{linear head}} & \multicolumn{2}{c}{\textbf{MLP head}} \\
        \cmidrule(lr){3-4}\cmidrule(lr){5-6}
        \textbf{Mixer} & \textbf{dose $\dose$} & seen & held-out & seen & held-out \\
        \midrule
        identity (\OurMethod{})       & 0.000 & 0.0000 & \textbf{0.0000} & 0.00000 & 0.00117 \\
        \textbf{placebo} (orthogonal) & 0.000 & 0.0000 & \textbf{0.0000} & 0.00000 & 0.00095 \\
        \midrule
        coupling $L{=}6$, $\lambda{=}0.5$ & 0.054 & 0.0252 & 0.0358 & 0.00002 & 0.01584 \\
        coupling $L{=}2$, $\lambda{=}1.0$ & 0.122 & 0.0349 & 0.0601 & 0.00002 & 0.00422 \\
        coupling $L{=}4$, $\lambda{=}1.0$ & 0.212 & 0.0444 & 0.0914 & 0.00005 & 0.06084 \\
        coupling $L{=}6$, $\lambda{=}1.0$ & 0.267 & 0.1002 & 0.1517 & 0.00010 & 0.07163 \\
        coupling $L{=}6$, $\lambda{=}1.5$ & 0.537 & 0.2690 & 0.3788 & 0.00047 & 0.17086 \\
        \bottomrule
    \end{tabular}
    \caption[Offline coverage test]{Excess risk ($\mathrm{MSE}/\mathrm{Var}(y)$, $0$ = exact
    recovery) on seen and held-out attribute combinations, for the offline test of
    Section~\ref{sec:exp_offline}. Mean over 5 seeds, rows sorted by dose. The placebo rotates every
    coordinate yet has $\dose=0$, and like the identity it recovers held-out combinations exactly.}
    \label{tab:offline_dose}
\end{table}

\paragraph{What the table supports.} Both dose-zero maps recover the held-out combinations exactly on
the linear head, which is part~(b) observed on real tokens (\ref{pred:linear}); the placebo rotates
every coordinate, so this is not the trivial result of leaving the tokens alone. With the linear
head, held-out risk rises at every step in $\dose$ and exceeds the risk on seen combinations at every
nonzero dose, part~(c) (\ref{pred:transfer}). The MLP head fits the seen combinations almost
perfectly at every dose, and its held-out risk rises overall, from about $0.001$ to $0.171$, so a
more expressive head does not restore transfer (\ref{pred:transfer}). It
does not rise at every step: it is lower at $\dose{=}0.122$ than at $\dose{=}0.054$, so for the MLP
the claim is a trend rather than strict monotonicity. Two limits apply. The grid is built from
principal-component bins of the model's own blocks rather than from ground-truth attributes, so the
test checks additivity in the factors the representation actually has; and the target is synthetic.

\paragraph{Mixing within attributes: protocol.} To separate nonlinearity from mixing across
attributes, we apply the coupling flow of Section~\ref{sec:dial} ($L{=}6$) to the standardized
position block ($2$ coordinates) and, as an independent random flow, to the appearance block ($4$
coordinates), leaving scale, depth and visibility untouched. The code remains a concatenation of
per-attribute codes, $(g(\vz_p),h(\vz_f))$. Tokens, grid, splits, targets, heads and the dose
estimator are those of Table~\ref{tab:offline_dose}. We also report how linearly each attribute can
still be read: the held-out $R^2$ of the best affine map from the mixed token to the original position
or appearance block (random half split of the tokens).

\begin{table}[htbp]
    \centering\small
    \setlength{\tabcolsep}{4.5pt}\renewcommand{\arraystretch}{1.1}
    \begin{tabular}{l c cc cc cc}
        \toprule
        & & \multicolumn{2}{c}{\textbf{readability $R^2$}} & \multicolumn{2}{c}{\textbf{linear head}} & \multicolumn{2}{c}{\textbf{MLP head}} \\
        \cmidrule(lr){3-4}\cmidrule(lr){5-6}\cmidrule(lr){7-8}
        \textbf{Mixer} & \textbf{dose $\dose$} & position & appearance & seen & held-out & seen & held-out \\
        \midrule
        identity (\OurMethod{})                  & 0.000 & 1.00 & 1.00 & 0.0000 & 0.0000 & 0.0000 & 0.0012 \\
        \midrule
        \multicolumn{8}{l}{\emph{across attributes (Table~\ref{tab:offline_dose})}}\\
        coupling $L{=}6$, $\lambda{=}0.5$        & 0.054 & 0.98 & 0.97 & 0.0252 & 0.0358 & 0.0000 & 0.0158 \\
        coupling $L{=}6$, $\lambda{=}1.0$        & 0.267 & 0.90 & 0.89 & 0.1002 & 0.1517 & 0.0001 & 0.0716 \\
        coupling $L{=}6$, $\lambda{=}1.5$        & 0.537 & 0.83 & 0.73 & 0.2690 & 0.3788 & 0.0005 & 0.1709 \\
        \midrule
        \multicolumn{8}{l}{\emph{within attributes}}\\
        coupling $L{=}6$, $\lambda{=}0.5$        & 0.010 & 0.94 & 0.95 & 0.0675 & 0.1290 & 0.0000 & 0.0245 \\
        coupling $L{=}6$, $\lambda{=}1.0$        & 0.028 & 0.96 & 0.92 & 0.0701 & 0.1401 & 0.0001 & 0.1129 \\
        coupling $L{=}6$, $\lambda{=}1.5$        & 0.061 & 0.54 & 0.92 & 0.1160 & 0.2538 & 0.0005 & 0.1813 \\
        coupling $L{=}6$, $\lambda{=}2.0$        & 0.046 & 0.65 & 0.87 & 0.1534 & 0.2617 & 0.0016 & 0.6521 \\
        coupling $L{=}6$, $\lambda{=}3.0$        & 0.039 & 0.70 & 0.85 & 0.1628 & 0.2514 & 0.0045 & 0.5949 \\
        coupling $L{=}6$, $\lambda{=}5.0$        & 0.044 & 0.54 & 0.79 & 0.1952 & 0.2824 & 0.0037 & 0.4333 \\
        \bottomrule
    \end{tabular}
    \caption[Offline test, mixing within attributes]{The offline test of Table~\ref{tab:offline_dose}
    with the coupling flow applied across attributes (the full token) or within them (position and
    appearance blocks separately). Readability: held-out affine $R^2$ from the mixed token to the
    original block. Excess risk ($\mathrm{MSE}/\mathrm{Var}(y)$) and dose as in
    Table~\ref{tab:offline_dose}, mean over 5 seeds.}
    \label{tab:offline_blockdiag}
\end{table}

\paragraph{What the within-attribute arms show.} The within-attribute perturbations are more
costly at comparable doses. At $\dose{=}0.061$ ($\lambda{=}1.5$), the linear head gives a held-out
risk of $0.254\pm0.073$, versus $0.036\pm0.007$ for the cross-attribute arm at
$\dose{=}0.054$; for the MLP the corresponding values are $0.181\pm0.087$ and
$0.016\pm0.011$ (s.e.m.\ over seeds). The MLP still fits the seen combinations below
$10^{-3}$. Even the mildest within-attribute arm, at $\dose{=}0.010$, has a linear held-out risk
close to the cross-attribute arm at $\dose{=}0.267$. In both families, the common change is a loss
of linear readability: position $R^2$ reaches $0.54$ at dose $0.06$ for the within-attribute arm,
whereas the cross-attribute arm retains $0.98$.

This does not conflict with Proposition~\ref{prop:factor}. The proposition treats each attribute
value as a single point; on that discrete grid, $(g(\vz_p),h(\vz_f))$ remains additive and part~(a)
applies. Here, however, the attributes vary continuously within each combination and the target is
linear in those continuous variables. A linear head can only approximate a bent attribute, and the
least-squares fit can trade errors between the two blocks. Those errors may cancel on seen combinations
without cancelling on unseen ones. An MLP can fit the seen combinations much more closely, but it is
not constrained to combine the attributes additively. Separate coordinates are therefore necessary
for the transfer result in part~(a), but they are not sufficient: the relevant coordinates must also
remain linearly readable from their own blocks.

There are two further caveats. The scalar dose understates these within-attribute perturbations because
only $6$ of the $10$ token coordinates are modified, with the strongest effect in the two-dimensional
position block; in this case the dose is not even monotone in $\lambda$. Finally, as in
Table~\ref{tab:offline_dose}, this is an offline experiment with a synthetic target. We did not test
the within-attribute perturbation online.

\paragraph{What the simple setting leaves out.} \emph{Nonlinear heads.} Part~(b) remains exact
for any head whose first layer is trainable and linear. Parts~(a) and~(c) give the two limiting cases;
the MLP results above and the online experiments show how the intermediate case behaves in practice.
\emph{Which attributes.} The DLP appearance vector $\vz_f$ is a single unstructured bag holding
colour, shape, rotation and lighting together, and nothing in a reconstruction objective asks it to
separate them. The split the architecture actually provides is position versus appearance, which is
the one the theory uses. \emph{Learned, not given.} Equation~\ref{eq:factorized} is assumed, whereas
\OurMethod{} has to learn its factorization and can partly fail to. The reward stop-gradient is
designed to protect it during online training (Appendix~\ref{app:stopgrad}).

\paragraph{Why a linear scramble is not an ablation.} Part~(b) rules out a common control. A rotation,
random linear map, or piecewise-linear map that is mostly absorbed by the first linear layer does not
change the relevant function class and therefore does not test format. Our first control, a LeakyReLU
between two random orthogonal matrices, gives $\dose=0.0068$ on real tokens and a linear reconstruction
$R^2$ of $0.93$. We treat it as a placebo, not as a format ablation. Any such ablation should be
reported together with its measured dose.

\section{Entanglement Dosing: Construction and Extended Results}
\label{app:dosing}

\subsection{The Dosing Mixer and Its Controls}
\label{app:mixer}

\paragraph{Dosing mixer.} Each particle token $\vp_t^k\in\mathbb{R}^{d_p}$ is passed, before the
aggregator, through the calibrated coupling flow of Section~\ref{sec:dial}. Concretely: (1) whiten
with per-coordinate moments frozen at calibration; (2) clamp to $\pm 8$ standard deviations; (3)
apply $L$ coupling layers, each permuting coordinates and updating one half by
$\vv\!\leftarrow\!\vv+s_i t_i(\vu)$ with $t_i$ a frozen two-hidden-layer MLP of width $64$;
(4) un-whiten and re-match the unmixed token's per-coordinate moments with a fixed diagonal affine,
so that no arm differs from another by a pure scale change. Steps (1), (2) and (4) are shared by
\emph{every} arm including the placebo and the identity, so the pipeline itself is never a
confound. Because mixing spreads the visibility score over other coordinates, the key-padding mask
of Appendix~\ref{app:comb_arch} is disabled in every dose arm, the identity included. Gains $s_i$
are set once, on a held-out calibration batch, so that
$\mathrm{std}(s_i t_i(\vu))=\lambda\,\mathrm{std}(\vv)$.

Two knobs define an arm. \textbf{Strength} $\lambda$ and \textbf{depth} $L$ both move the realized
dose $\dose$; that they move it along a \emph{single} axis is what the $L{=}4$ arms of
Table~\ref{tab:online_dose} verify (Appendix~\ref{app:dose_extended}).

\paragraph{Controls.} The \textbf{placebo} replaces the coupling core with a frozen random
orthogonal matrix, while keeping whitening, clamping, and moment matching unchanged. The
\textbf{linear twins} use linear maps whose singular-value spectra are fitted to match either
$\mathrm{cond}(J)$ or $\mathrm{cond}(\mathrm{cov})$ of the coupling arm. For a linear map on
whitened input, $\mathrm{cov}_{\mathrm{out}}=W^\top W$, so
$\mathrm{cond}(\mathrm{cov})=\mathrm{cond}(J)^2$ exactly; one linear map therefore cannot match
both quantities at once. The coupling flow avoids this constraint because its shear leaves the
preserved half's variance unchanged. At $\lambda{=}1$, for example,
$\mathrm{cond}(J)=34.6$ and $\mathrm{cond}(\mathrm{cov})=119.6$, whereas a linear map with the
same Jacobian conditioning has $\mathrm{cond}(\mathrm{cov})=1197$. We therefore include both twins.
The pre-specified falsification criterion is simple: if the coupling arm underperforms both twins,
the effect cannot be attributed to conditioning on either axis.

\paragraph{Verification.} Over the full $N{\cdot}d_p$ scene we measure
$\lvert\log\det J\rvert\le10^{-6}$, a closed-form inverse round-trip error below $4{\times}10^{-6}$,
and fewer than $10^{-3}$ of coordinates clamped, so no information is lost to saturation.
% SHARED-ARM (withheld; restore if reviewers ask)
\iffalse
Three further checks certify the scope axis. The first shared layer's term equals
the token average of the within-entity map's own terms exactly ($0.00\mathrm{e}{+0}$), with identical
nets and permutations, so the two scopes share one construction rather than two similar ones. Every
token of a frame receives the same perturbation to $2\mathrm{e}{-7}$ relative, and after subtracting
each frame's mean token the shared map is the identity. Relabelling particles leaves the output
unchanged to $3\mathrm{e}{-6}$ relative through the mixer and $1.3\mathrm{e}{-6}$ through the trained
heads, which is the property that lets the same scene produce the same policy input under any
particle-to-object binding. \texttt{identity} is bit-identical across scopes.
\fi

\subsection{Extended Dose--Response Analysis}
\label{app:dose_extended}

\begin{table}[htbp]
    \centering\small
    \setlength{\tabcolsep}{4pt}\renewcommand{\arraystretch}{1.1}
    % AUTO-GENERATED by evals/fig3_new_suites.py -- do not edit by hand.
\begin{tabular}{l c c c c c}
    \toprule
    \textbf{Mixer} & \textbf{dose $\dose$} & \textbf{$R^2$ pos.\ / col.} & \textbf{ID return} & \textbf{vs.\ \OurMethod{}} & \textbf{transfer gap} \\
    \midrule
    \multicolumn{6}{l}{\textbf{OCRL-Reach (2D, sparse reward, $100$k steps, $7$ of $16$ cells seen)}}\\
        \OurMethod{} (identity) & 0.000 & $1.00$ / $0.76$ & $\mathbf{70.2}\pm2.0$ & -- & $-1.5\pm5.2$ \\
        placebo (orthogonal) & 0.000 & $1.00$ / $0.76$ & $70.2\pm2.9$ & $0\%$ & $-2.1\pm4.7$ \\
        linear twin, $\mathrm{cov}$-matched & 0.000 & $1.00$ / $0.76$ & $67.9\pm2.2$ & $-3\%$ & $+4.2\pm1.9$ \\
        coupling $L{=}6,\lambda{=}0.75$ & 0.142 & $0.91$ / $0.68$ & $62.2\pm2.0$ & $-11\%$ & $-16.0\pm3.3$ \\
        coupling $L{=}6,\lambda{=}1$ & 0.228 & $0.87$ / $0.61$ & $51.5\pm1.9$ & $-27\%$ & $-22.0\pm3.1$ \\
        coupling $L{=}6,\lambda{=}1.2$ & 0.356 & $0.83$ / $0.53$ & $48.7\pm1.9$ & $-31\%$ & $-26.2\pm1.9$ \\
        coupling $L{=}6,\lambda{=}1.5$ & 0.629 & $0.78$ / $0.45$ & $44.4\pm1.8$ & $-37\%$ & $-30.2\pm3.5$ \\
    \midrule
    \multicolumn{6}{l}{\textbf{OCRL-OOO-Hard (2D, sparse reward, $250$k steps, $19$ of $25$ cells seen)}}\\
        \OurMethod{} (identity) & 0.000 & $1.00$ / $0.66$ & $\mathbf{49.7}\pm3.7$ & -- & $-2.3\pm2.7$ \\
        placebo (orthogonal) & 0.000 & $1.00$ / $0.66$ & $52.6\pm3.7$ & $+6\%$ & $-4.0\pm5.4$ \\
        linear twin, $\mathrm{cov}$-matched & 0.000 & $1.00$ / $0.66$ & $49.5\pm1.9$ & $0\%$ & $-5.1\pm3.0$ \\
        linear twin, $\mathrm{jac}$-matched & 0.000 & $1.00$ / $0.66$ & $47.3\pm4.3$ & $-5\%$ & $-11.6\pm4.3$ \\
        coupling $L{=}6,\lambda{=}0.75$ & 0.132 & $0.94$ / $0.66$ & $50.4\pm1.7$ & $+2\%$ & $-24.2\pm1.8$ \\
        coupling $L{=}6,\lambda{=}1$ & 0.232 & $0.88$ / $0.58$ & $35.9\pm2.6$ & $-28\%$ & $-32.0\pm3.4$ \\
        coupling $L{=}6,\lambda{=}1.2$ & 0.374 & $0.83$ / $0.51$ & $25.9\pm3.6$ & $-48\%$ & $-42.1\pm2.7$ \\
        coupling $L{=}6,\lambda{=}1.5$ & 0.656 & $0.77$ / $0.45$ & $19.8\pm2.2$ & $-60\%$ & $-46.2\pm2.6$ \\
    \midrule
    \multicolumn{6}{l}{\textbf{GA-Cube (3D, dense reward, $300$k steps, $6$ of $8$ cells seen)}}\\
        \OurMethod{} (identity) & 0.000 & $0.97$ / $0.55$ & $\mathbf{175.0}\pm3.4$ & -- & $-0.2\pm1.4$ \\
        placebo (orthogonal) & 0.000 & $0.97$ / $0.55$ & $165.0\pm3.7$ & $-6\%$ & $-2.7\pm3.1$ \\
        linear twin, $\mathrm{jac}$-matched & 0.000 & $0.97$ / $0.55$ & $167.0\pm3.7$ & $-5\%$ & $-1.4\pm1.1$ \\
        coupling $L{=}6,\lambda{=}0.75$ & 0.159 & $0.91$ / $0.50$ & $158.0\pm3.4$ & $-10\%$ & $-9.0\pm2.1$ \\
        coupling $L{=}6,\lambda{=}1$ & 0.203 & $0.82$ / $0.49$ & $144.3\pm3.7$ & $-18\%$ & $-11.4\pm2.1$ \\
        coupling $L{=}6,\lambda{=}2$ & 0.222 & $0.63$ / $0.42$ & $131.2\pm4.0$ & $-25\%$ & $-20.7\pm1.4$ \\
        coupling $L{=}6,\lambda{=}3$ & 0.273 & $0.42$ / $0.39$ & $120.2\pm4.0$ & $-31\%$ & $-27.5\pm3.2$ \\
    \bottomrule
\end{tabular}

    \caption[Online dose--response, position $\times$ colour suites]{Per-arm numbers behind
    Figure~\ref{fig:dose_response}. $R^2$: affine probe from the mixed representation to true
    position and colour on the suite's frozen snapshot, held out by episode. ID return: mean over each
    seed's last $25$k steps, $\pm$ s.e.m.\ over $3$ seeds ($5$ on OCRL-OOO-Hard, $4$ for its
    $L{=}6,\lambda{=}1.2$ arm). Transfer gap: held-out minus
    in-distribution return at matched in-distribution skill ($60$--$90\%$ of \OurMethod{}'s final),
    as a percentage of \OurMethod{}'s final return, $\pm$ s.e.m.\ over seeds. Every arm is an exact
    bijection of every other.}
    \label{tab:online_dose_pa}
\end{table}

\begin{table}[t]
    \centering\small
    \setlength{\tabcolsep}{5pt}\renewcommand{\arraystretch}{1.1}
    % AUTO-GENERATED by evals/paper_results.py -- do not edit by hand.
\begin{tabular}{l c c c}
    \toprule
    \textbf{Mixer} & \textbf{dose $\dose$} & \textbf{Return} & \textbf{vs.\ \OurMethod{}} \\
    \midrule
    \multicolumn{4}{l}{\textbf{OCRL-OOO-Hard (2D, sparse reward)}}\\
        \multicolumn{4}{l}{\emph{Dose-zero controls}}\\
        \OurMethod{} (identity) & 0.000 & $\mathbf{49.7}\pm3.7$ & -- \\
        placebo (orthogonal) & 0.000 & $52.6\pm3.7$ & $+6\%$ \\
        linear twin, $\mathrm{cov}$-matched & 0.000 & $49.5\pm1.9$ & $0\%$ \\
        linear twin, $\mathrm{jac}$-matched & 0.000 & $47.3\pm4.3$ & $-5\%$ \\
        \multicolumn{4}{l}{\emph{Dose ladder}}\\
        coupling $L{=}4,\lambda{=}1.0$ & 0.131 & $45.1\pm1.8$ & $-9\%$ \\
        coupling $L{=}6,\lambda{=}0.75$ & 0.132 & $50.4\pm1.7$ & $+2\%$ \\
        coupling $L{=}6,\lambda{=}0.85$ & 0.173 & $41.2\pm4.7$ & $-17\%$ \\
        coupling $L{=}6,\lambda{=}0.925$ & 0.203 & $38.0\pm2.1$ & $-24\%$ \\
        coupling $L{=}4,\lambda{=}1.38$ & 0.222 & $31.6\pm1.8$ & $-36\%$ \\
        coupling $L{=}6,\lambda{=}1.0$ & 0.232 & $35.9\pm2.6$ & $-28\%$ \\
        coupling $L{=}6,\lambda{=}1.2$ & 0.374 & $25.9\pm3.6$ & $-48\%$ \\
        coupling $L{=}6,\lambda{=}1.5$ & 0.656 & $19.8\pm2.2$ & $-60\%$ \\
    \midrule
    \multicolumn{4}{l}{\textbf{MOF-Reach (3D, dense reward)}}\\
        \multicolumn{4}{l}{\emph{Dose-zero controls}}\\
        \OurMethod{} (identity) & 0.000 & $\mathbf{66.1}\pm4.9$ & -- \\
        placebo (orthogonal) & 0.000 & $64.6\pm2.9$ & $-2\%$ \\
        linear twin, $\mathrm{jac}$-matched & 0.000 & $64.7\pm1.9$ & $-2\%$ \\
        \multicolumn{4}{l}{\emph{Dose ladder}}\\
        coupling $L{=}6,\lambda{=}0.75$ & 0.096 & $52.4\pm5.9$ & $-21\%$ \\
        coupling $L{=}6,\lambda{=}1.0$ & 0.174 & $48.9\pm5.4$ & $-26\%$ \\
        coupling $L{=}6,\lambda{=}1.5$ & 0.416 & $31.9\pm5.3$ & $-52\%$ \\
    \bottomrule
\end{tabular}

    \caption[Online dose--response, full OCRL-OOO-Hard ladder and MOF-Reach]{In-distribution return
    at a fixed $250$k-step budget on the full OCRL-OOO-Hard ladder, with the $L{=}4$ arms and the
    intermediate rungs, and on MOF-Reach (3D), a fourth suite without held-out cells. Return is the
    mean over each seed's last $25$k steps, $\pm$ s.e.m.\ over $5$ seeds ($4$ for OCRL-OOO-Hard
    $L{=}6,\lambda{=}1.2$). Every arm is an exact bijection of every other: only the coordinate system
    differs. On OCRL-OOO-Hard the four dose-zero arms span $47.3$--$52.6$ ($-5\%$ to $+6\%$), an
    empirical null band within which nothing is resolved. Doses are measured on each run's own
    checkpoint. MOF-Reach's $\mathrm{cov}$-matched twin is omitted because it is not a valid control
    on this suite (see the MOF-Reach paragraph below); the twins' construction and conditioning are in
    Appendix~\ref{app:mixer}.}
    \label{tab:online_dose}
\end{table}

\paragraph{Protocol and statistics.} Figure~\ref{fig:dose_response} and Table~\ref{tab:online_dose_pa}
summarize the three suites with held-out cells. For each seed, in-distribution return is averaged over
the final $25$k steps of a fixed budget: $100$k for OCRL-Reach, $250$k for OCRL-OOO-Hard, and $300$k for
GA-Cube. We use three seeds, except for OCRL-OOO-Hard, which uses five. Held-out return is measured
from the same trained agent on the held-out cells at each evaluation point. The training sets contain
$7$ of $16$ (colour, quadrant) cells on OCRL-Reach, $6$ of $8$ on GA-Cube, and $19$ of $25$ (shape,
colour) combinations on OCRL-OOO-Hard. Dose is measured separately on each suite's frozen tokens,
since a fixed $\lambda$ need not give the same $\dose$ across token geometries. On the position
$\times$ colour suites, the weakest dosed arm falls below the null band at $p{=}0.05$ on OCRL-Reach
($-11\%$) and $p{=}0.02$ on GA-Cube ($-10\%$), using Welch tests over seeds. The dose-zero arms
are unresolved from \OurMethod{} on all three suites ($p\geq0.12$). The transfer gap separates dosed
from dose-zero arms with $p{=}5{\times}10^{-7}$, $3{\times}10^{-5}$, and $2{\times}10^{-11}$ on
OCRL-Reach, GA-Cube, and OCRL-OOO-Hard, respectively; correlations with dose are $-0.84$, $-0.89$,
and $-0.86$. The full OCRL-OOO-Hard ladder and MOF-Reach in Table~\ref{tab:online_dose} provide
more low-dose points, both linear twins on one suite, and matched arms of different depth.

\paragraph{The two-axis bracket.} On OCRL-OOO-Hard, the two linear twins bracket the coupling arm
on the two conditioning axes. The $\mathrm{cov}$-matched twin has the same covariance conditioning
but about $3\times$ easier Jacobian conditioning; the $\mathrm{jac}$-matched twin has the same
Jacobian conditioning but is $10\times$ harder on covariance conditioning, which is the quantity
that affects optimization here. Both twins remain within $5\%$ of \OurMethod{}, whereas the coupling
arm at matched nominal strength loses $28\%$. Neither conditioning statistic orders the four
dose-zero arms, whose returns range from $47.3$ to $52.6$ ($-5\%$ to $+6\%$). By the criterion in
Section~\ref{sec:dial}, the dose effect is therefore not explained by either conditioning measure.
OCRL-Reach and GA-Cube each include one twin; in both cases it stays within the null band while the
matched coupling arm loses $27\%$ and $18\%$, respectively.

\paragraph{The transfer gap does not depend on the band.} The comparison band was chosen on
OCRL-OOO-Hard after those runs were completed. We therefore repeat the analysis over several bands
to check how sensitive the result is to that choice. Over bands of width $30$ points, the dose-zero arms
lead the dosed arms by $8.3$, $14.0$, $23.8$ and $27.0$ points on OCRL-Reach and by $8.3$, $13.0$,
$15.7$ and $16.6$ on GA-Cube, for bands starting at $40$, $50$, $60$ and $70\%$ of \OurMethod{}'s
final return, with correlation to dose over seeds between $-0.54$ and $-0.90$. The only unresolved
case is the lowest band on OCRL-Reach ($p{=}0.07$), where both evaluations sit closest to the reward
floor; the wide bands $40$--$100\%$ and $50$--$100\%$ give $15.9$ and $17.9$ points on OCRL-Reach and
$11.4$ and $12.3$ on GA-Cube. On OCRL-OOO-Hard every band between $40\%$ and $100\%$ puts the dosed
arms of Figure~\ref{fig:dose_response} $20$--$30$ points below the controls ($r$ between $-0.84$ and
$-0.87$), and $19$--$29$ points with the full ladder of Table~\ref{tab:online_dose}, including the
$L{=}4$ arms and the $\lambda{=}0.85$ and $0.925$ rungs.

\paragraph{Readability is comparable within a suite, not across suites.} $R^2$ normalizes probe
error by the variance of the target. A suite in which the task objects occupy less of the image will
therefore report a lower $R^2$ for the same absolute error. This is what separates the 3D suites from the 2D ones: a fixed camera
that must see the robot and the table confines the objects' workspace to a small part of the image,
whereas the OCRL arena fills it. At matched dose the absolute error is the same across suites: on a
probe whose targets are centred on each frame's mean object position, $0.1435$ on OCRL-OOO-Hard at $\dose{=}0.37$ against $0.1438$ on MOF-Reach at
$\dose{=}0.42$ (DLP units), while MOF-Reach's task objects span about $2.5\times$ less of the image
($0.16$ against $0.39$), which is why its $R^2$ falls to $0.16$ where OCRL-OOO-Hard's stays at $0.86$. Return, as a
share of each suite's \OurMethod{}, follows the absolute error as one relation across both suites
($r{=}{-}0.89$ over all $18$ arms, ${-}0.97$ over the $11$ dosed arms) where it follows $R^2$ only
within each ($r{=}0.56$ pooled). The
same holds for GA-Cube against the OCRL suites on the absolute probe of
Figure~\ref{fig:dose_response}a: at matched dose ($\dose{\approx}0.20$) the mixer displaces position
by the same absolute error on both ($0.14$ in DLP units), while the true positions spread $0.25$ on
GA-Cube against $0.41$ on OCRL. We also tested the natural alternative, that a 2D code writes a 3D
position through position and scale jointly and is therefore more fragile under mixing. It is not
supported: the probe's target is the object's projected image position, the projection adds only a
constant floor (MOF-Reach's \OurMethod{} reads position at $0.95$), depth and scale carry about
$0.1\%$ of the token variance on OCRL-OOO-Hard and MOF-Reach and under $1\%$ on GA-Cube, and on
GA-Cube an object's inferred scale correlates only weakly with its image position ($|r|\leq0.21$).
GA-Cube
also shows that $\dose$, a variance share over the whole token, can understate the damage to the
attribute a task reads: from $\lambda{=}2$ to $3$ its $\dose$ rises by only $0.05$ while position
readability falls from $0.63$ to $0.42$.

\paragraph{The shape of the curve at low dose.} On doses measured from each run's
own checkpoint, the last OCRL-OOO-Hard arm inside the null band is $\dose{=}0.13$ ($50.4$, $+2\%$). At
$\dose{=}0.17$ return falls below the band without being resolved from \OurMethod{} ($-17\%$,
$p{=}0.20$, Welch over seeds), and the first resolved deficit is at $\dose{=}0.20$ ($-24\%$,
$p{=}0.03$). Past it the $L{=}6$ ladder declines steadily: $-28\%$ at
$0.23$, $-48\%$ at $0.37$ and $-60\%$ at $0.66$. MOF-Reach, with three dosed arms, shows the same
monotone decline ($-21\%$, $-26\%$, $-52\%$ at $\dose{=}0.10$, $0.17$, $0.42$). OCRL-OOO-Hard is the only
suite on which a dosed arm stays inside the null band: on MOF-Reach, OCRL-Reach and GA-Cube the
weakest dosed arm already falls below it, so we read the in-band arm as a cost too small to resolve
at five seeds rather than as a threshold below which the head absorbs the scramble.

\paragraph{Depth is controlled at two points.} We pair each $L{=}4$ arm with the closest $L{=}6$
arm in measured dose. This lets us vary depth while keeping the realized dose nearly fixed:
$L{=}4,\lambda{=}1.0$ against $L{=}6,\lambda{=}0.75$ at $\dose{=}0.131$ and $0.132$ ($45.1\pm1.8$
against $50.4\pm1.7$, $p{=}0.06$), and $L{=}4,\lambda{=}1.38$ against $L{=}6,\lambda{=}1.0$ at
$\dose{=}0.222$ and $0.232$ ($31.6\pm1.8$ against $35.9\pm2.6$, $p{=}0.22$). Neither pair is resolved,
so ``more layers hurt more'' is not supported, and if anything the shallower map costs slightly more.
Readability accounts for that residual: at matched dose the $L{=}4$ arms read true position slightly
worse ($0.92$ against $0.94$, $0.84$ against $0.88$) and far worse when the probe is scored on
(quadrant, colour) cells it was not fitted on ($0.76$ against $0.96$, $0.59$ against $0.91$), so on
the readability axis they fall in line with the $L{=}6$ ladder rather than below it.

% SHARED-ARM (withheld; restore if reviewers ask)
\iffalse
\paragraph{The scope axis: what is measured before the online arms.} At matched $\lambda$ the
scene-shared arm carries less scalar dose than its within-entity partner at $\lambda{=}1.0$ ($0.116$
against $0.261$) but a comparable amount at $\lambda{=}1.5$ ($0.57$ against $0.76$), where it damages
the linear readability of position more ($R^2$ $0.47$ against $0.76$) while leaving within-frame
differences exactly intact. Scalar dose, per-attribute readability and damage to between-entity
differences therefore disagree about these pairs, which is why the comparison is made at identical
$\lambda$ and identical construction rather than at a matched statistic. We also tried to anticipate
the online outcome with set-based probe heads trained offline on held-out attribute combinations,
with a validation rule fixed in advance: the probe had to reproduce the online ordering of arms
already run. Neither an additive nor a relational target did (both failed to reproduce the
insensitivity of the pooled cross-entity arm to $\lambda$), so we report no offline prediction for
the scope axis and let the online runs decide.
\fi

\paragraph{The twins' residual.} We report the residual rather than treating the two twins as an
exact tie. Both have an anisotropic spectrum that the orthogonal placebo lacks, so the aggregator's
first layer $W_{\mathrm{proj}}$ must learn the inverse spectrum. That is an optimization cost, not a
representational limitation, and Proposition~\ref{prop:factor}(b) does not rule it out. With the
current budget we cannot separate that effect from any remaining difference between the twins. This
caveat does not apply to the dose effect itself: at the highest doses, its relative size is within
three percentage points of its value from $100$k onward (Appendix~\ref{app:aulc}), rather than showing
the delayed recovery expected from a merely slower arm.

\paragraph{MOF-Reach: a control that must itself be validated.} On MOF-Reach, the
$\mathrm{cov}$-matched twin is \emph{not a valid control}. Matching covariance conditioning requires
inverting the token correlation matrix, which is nearly singular because most appearance coordinates
vary little in this fixed scene. The resulting map is $14\times$ harder on $\mathrm{cond}(J)$ than
the coupling arm it is intended to control, so it is a lossy arm rather than a dose-zero control and
underperforms accordingly. The $\mathrm{jac}$-matched twin does not invert that matrix, is matched to
within $1.2\times$, and ties \OurMethod{}. Because the two twins behave differently across suites,
we treat validation of the control itself as part of the analysis.

\subsection{Sample Efficiency: Area Under the Learning Curve}
\label{app:aulc}

Prediction \ref{pred:dose} implies that a larger dose should reduce return at a fixed interaction
budget, which would appear as lower sample efficiency. We cannot use a threshold-crossing statistic
(``steps to reach $x\%$ of the reference'') because no arm has plateaued by $250$k and the high-dose
arms never reach several reference levels based on \OurMethod{}. The statistic is therefore censored
precisely where the effect is largest. Instead, we report normalized area under the evaluation curve,
$\mathrm{AULC} = \frac{1}{T}\int_0^{T} R(t)\,dt$ with $T=250$k, computed per seed and averaged,
which is well defined for every arm and requires no convergence assumption
(Table~\ref{tab:aulc}, OCRL-OOO-Hard and MOF-Reach). AULC orders the dosed arms as final return does
on both suites. On the position $\times$ colour suites of Section~\ref{sec:exp_dose} it does not
separate dose from a slow start: GA-Cube's $\mathrm{jac}$-matched twin trails \OurMethod{} by $49\%$
at $150$k and by $5\%$ at $300$k, so its area is as low as that of the weakest dosed arm, and on
OCRL-Reach the placebo's area falls below the weakest dosed arm's for the same reason. We therefore
compare those suites at the end of a fixed budget only.

\begin{table}[htbp]
    \centering\small
    \setlength{\tabcolsep}{5pt}\renewcommand{\arraystretch}{1.1}
    % AUTO-GENERATED by evals/paper_results.py -- do not edit by hand.
\begin{tabular}{l c c c c c}
    \toprule
    \textbf{Mixer} & \textbf{dose $\dose$} & \textbf{AULC} & \textbf{vs.\ \OurMethod{}} & \textbf{gap @100k} & \textbf{gap @250k} \\
    \midrule
    \multicolumn{6}{l}{\textbf{OCRL-OOO-Hard (2D, sparse reward)}}\\
    \OurMethod{} (identity) & 0.000 & $33.9\pm1.5$ & -- & -- & -- \\
    placebo (orthogonal) & 0.000 & $34.7\pm1.4$ & $+3\%$ & $-6\%$ & $+6\%$ \\
    linear twin, $\mathrm{cov}$-matched & 0.000 & $30.6\pm1.6$ & $-10\%$ & $-18\%$ & $0\%$ \\
    linear twin, $\mathrm{jac}$-matched & 0.000 & $30.6\pm1.1$ & $-10\%$ & $-10\%$ & $-5\%$ \\
    coupling $L{=}4,\lambda{=}1.0$ & 0.131 & $29.5\pm1.0$ & $-13\%$ & $-16\%$ & $-9\%$ \\
    coupling $L{=}6,\lambda{=}0.75$ & 0.132 & $30.4\pm1.1$ & $-10\%$ & $-16\%$ & $+2\%$ \\
    coupling $L{=}6,\lambda{=}0.85$ & 0.173 & $26.7\pm1.7$ & $-21\%$ & $-30\%$ & $-17\%$ \\
    coupling $L{=}6,\lambda{=}0.925$ & 0.203 & $24.2\pm1.0$ & $-29\%$ & $-28\%$ & $-24\%$ \\
    coupling $L{=}4,\lambda{=}1.38$ & 0.222 & $22.8\pm0.7$ & $-33\%$ & $-32\%$ & $-36\%$ \\
    coupling $L{=}6,\lambda{=}1.0$ & 0.232 & $23.3\pm1.2$ & $-31\%$ & $-36\%$ & $-28\%$ \\
    coupling $L{=}6,\lambda{=}1.2$ & 0.374 & $18.4\pm1.5$ & $-46\%$ & $-38\%$ & $-48\%$ \\
    coupling $L{=}6,\lambda{=}1.5$ & 0.656 & $15.0\pm0.7$ & $-56\%$ & $-57\%$ & $-60\%$ \\
    \midrule
    \multicolumn{6}{l}{\textbf{MOF-Reach (3D, dense reward)}}\\
    \OurMethod{} (identity) & 0.000 & $57.5\pm4.5$ & -- & -- & -- \\
    placebo (orthogonal) & 0.000 & $59.8\pm3.4$ & $+4\%$ & $+11\%$ & $-2\%$ \\
    linear twin, $\mathrm{jac}$-matched & 0.000 & $55.5\pm3.6$ & $-3\%$ & $+3\%$ & $-2\%$ \\
    coupling $L{=}6,\lambda{=}0.75$ & 0.096 & $44.3\pm3.7$ & $-23\%$ & $-15\%$ & $-21\%$ \\
    coupling $L{=}6,\lambda{=}1.0$ & 0.174 & $38.8\pm4.2$ & $-33\%$ & $-29\%$ & $-26\%$ \\
    coupling $L{=}6,\lambda{=}1.5$ & 0.416 & $24.4\pm5.0$ & $-58\%$ & $-52\%$ & $-52\%$ \\
    \bottomrule
\end{tabular}

    \caption[Area under the learning curve]{Normalized area under the evaluation curve up to $250$k
    (mean return over training), mean $\pm$ s.e.m.\ over seeds, and the relative return gap to
    \OurMethod{} at $100$k and at $250$k, each over a trailing $25$k-step window.}
    \label{tab:aulc}
\end{table}

\paragraph{Why a fixed budget is not a hidden caveat.} The OCRL-OOO-Hard and MOF-Reach ladders are
reported at $250$k without claiming convergence, and the reason this is safe is that the largest
deficits are stable in \emph{relative} terms well before the budget ends: at $\dose{=}0.66$ on
OCRL-OOO-Hard the gap to \OurMethod{} is $-57\%$ at $100$k against $-60\%$ at $250$k, and at
$\dose{=}0.42$ on MOF-Reach it is $-52\%$ at both. At intermediate doses the gap moves by up to ten points between $100$k and
$250$k, in both directions ($-36\%$ to $-28\%$ at $\dose{=}0.23$, $-38\%$ to $-48\%$ at $0.37$), with
no systematic narrowing. Neither pattern is the signature of arms that are merely slower and would
eventually catch up. The dose-zero residual among the controls is a different matter and we do not
make the same claim about it: the $\mathrm{cov}$-matched twin trails \OurMethod{} by $18\%$ at $100$k
and ties it at $250$k, so there a rate difference and an asymptotic one are not separable at this
budget.

\section{Reward-Free Control from Written Objectives}
\label{sec:exp_mppi}

Section~\ref{sec:exp_dose} asks what a \emph{learned} head can extract from the representation,
and readability itself is measured with another learned map. Addressability is stricter: it asks
whether we can specify the task directly in the latent coordinates. If the coordinates really carry
their named attributes, an objective can be written in terms of $\vz_p$ and $\vz_f$ without learning
another head. We test this by driving a \emph{frozen} \OurMethod{} with latent MPPI, using no learned
reward, goal image, or retraining (Appendix~\ref{app:analytical_mppi}).

\begin{figure}[t]
    \centering
    \includegraphics[width=0.6\linewidth]{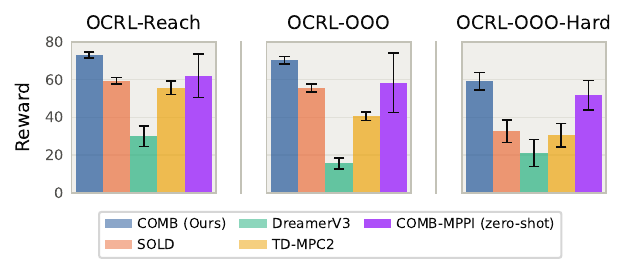}
    \caption[Reward-free planning on a frozen COMB]{\textbf{Reward-free planning on a frozen
    \OurMethod{}.} Return on the three OCRL tasks of a frozen \OurMethod{} driven through a latent MPPI
    loop by objectives written over the named coordinates of Eq.~\ref{eq:particle}
    (\OurMethod{}-MPPI, zero-shot), against the trained \OurMethod{} policy and the trained baselines.
    No learned reward, goal image or retraining is used. Objectives and optimization in
    Appendix~\ref{app:analytical_mppi}.}
    \label{fig:mppi_zero_shot}
\end{figure}

\begin{figure}[b]
    \centering
    \includegraphics[width=0.72\linewidth]{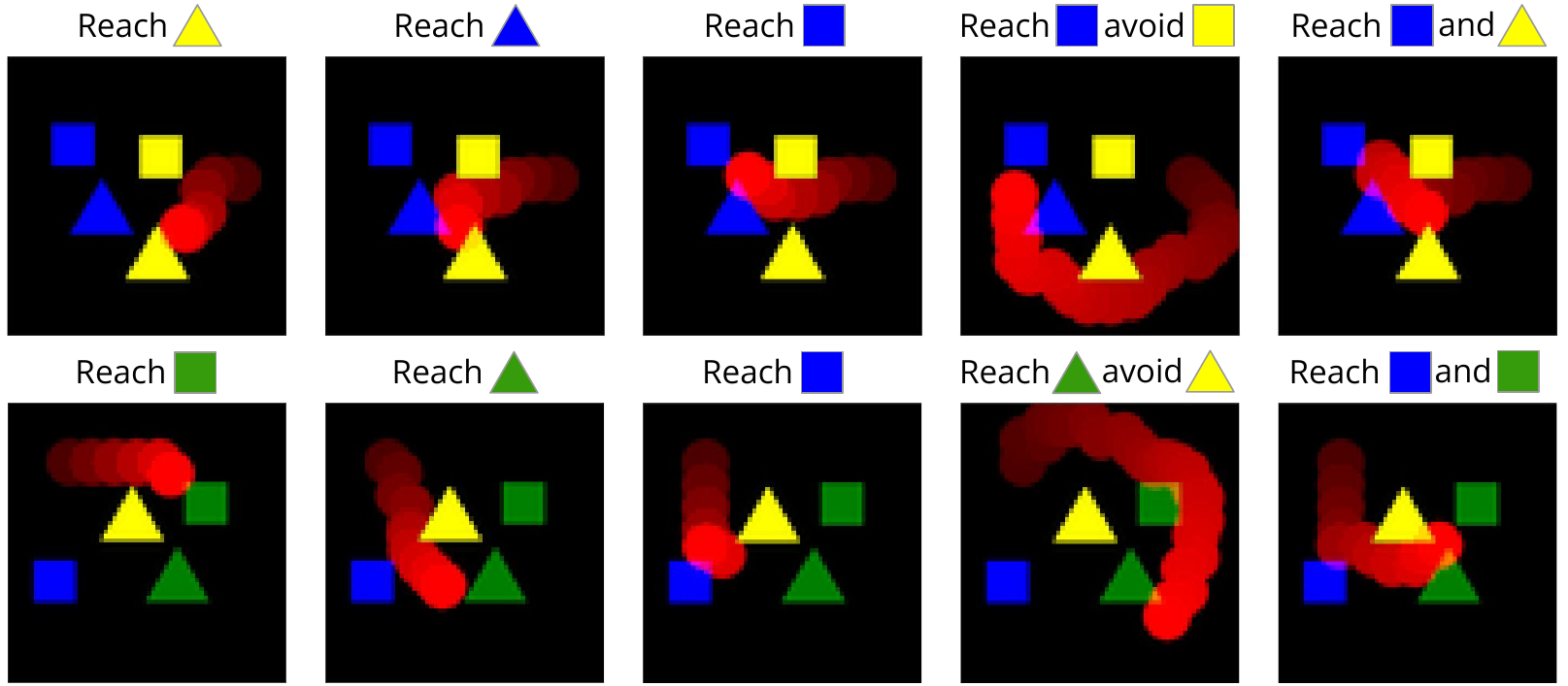}
    \caption[Zero-shot control from written objectives]{One frozen \OurMethod{} driven by different
    written objectives (reach a named object, reach one and avoid another, reach two in turn), with
    no retraining between panels.}
    \label{fig:mppi_multi}
\end{figure}

On the three OCRL tasks, the frozen model recovers most of the return of the fully trained
\OurMethod{} policy (Figure~\ref{fig:mppi_zero_shot}). The same model can also reach a named object,
avoid another, and visit two objects in sequence by changing only the written objective
(Figure~\ref{fig:mppi_multi}). A holistic latent does not expose coordinates to which such an
objective can be attached. Standard alternatives specify a goal image
~\citep{mendonca2021lexa,zhou2025dinowm} or a prompt grounded by a foundation model
~\citep{mazzaglia2024genrl}; we do not evaluate those alternatives here. The distinction is that a
goal image specifies one \emph{instance} of a task, whereas a written objective can specify the task
\emph{itself}. Relational or negated tasks, such as ``the odd one out'' or ``reach this and avoid
that'', have no fixed goal image because the target depends on the episode. SOLD provides the closest
object-centric contrast: it has entities, but its slots are unstructured embeddings, so position or
colour cannot be addressed without first learning a probe.

\paragraph{Relation to other planners.} Goal-conditioned agents such as
LEXA~\citep{mendonca2021lexa} can only be given goals that look like their own observations.
Object-centric planners that impose explicit spatial
constraints~\citep{wang2021doin,ferraro2024representing}, like object-centric world models built on
slots~\citep{mosbach2025sold}, on external segmentation~\citep{rubinstein2025ocaam,zhang2025ocstorm}
or on externalized heads~\citep{nishimoto2025stica,feng2025fiocwm}, keep each entity as an
unstructured slot embedding, which leaves no named coordinates to write an objective over.

\subsection{Objectives and Optimization}
\label{app:analytical_mppi}

We define analytical reward functions $r(\hat{\vz}_t; \mathcal{G})$ directly on the predicted
factorized state
$\hat{\vz}_t = \{ (\vz^{(k)}_{p}, \vz^{(k)}_{d}, \vz^{(k)}_{s}, \vz^{(k)}_{v},
\vz^{(k)}_{f}) \}_{k=1}^K$, where $\mathcal{G}$ specifies the task constraint. The attributes
can then be combined to express several task types:
\begin{itemize}
    \item \emph{Target Reach}: a target is identified by matching a reference appearance
    $\vz^{\star}_{f}$ against the current particles' features $\vz^{(k)}_{f}$; the objective
    minimizes the geometric distance between the agent and the target via their spatial coordinates
    $\vz^{(k)}_{p}$.
    \item \emph{Odd-One-Out Reach}: pairwise cosine similarities among the appearance features
    $\vz^{(k)}_{f}$ of visible particles ($\vz^{(k)}_{v} > \epsilon$) select the target as the
    particle least similar to the cluster, and the planner minimizes the agent's spatial distance
    ($\vz^{(k)}_{p}$) to it.
    \item \emph{Target Reach with Obstacle Avoidance}: a target and an obstacle are identified via
    their appearance features $\vz^{(k)}_{f}$; the reward couples an attractive term with a
    repulsive penalty on states where the agent approaches the obstacle's spatial coordinates.
\end{itemize}

An imagined trajectory of $h$ steps is scored by
\begin{equation}
    J(\va_{1:h}) \;=\; \sum_{t=1}^{h} \Big[\, r(\hat{\vz}_t; \mathcal{G}) + w_{\Delta}\, \Delta r_t \,\Big],
    \label{eq:mppi_obj}
\end{equation}
Here $r(\cdot)$ maps latent geometry and appearance to a scalar, while $\Delta r_t$ is the
step-to-step change in the geometric term and serves as an optional progress bonus
($w_{\Delta}{=}0$ disables it). No learned reward model or value head is used. We optimize
Eq.~\ref{eq:mppi_obj} with Model-Predictive Path Integral (MPPI) control
~\citep{williams2017mppi} for both continuous and discrete actions. At each iteration we sample
candidate sequences from a Gaussian or categorical proposal (with Gumbel-max sampling for the latter),
roll them out under the frozen action-conditioned dynamics, and reweight the better sequences to update
the proposal.

\begin{table}[b]
    \centering
    \scriptsize
    \setlength{\tabcolsep}{2.5pt}
    \newcommand{\std}[1]{_{\pm #1}}
    \begin{tabular}{c c l c c | c c}
        & & & \multicolumn{2}{c|}{\textbf{Reconstruction}} & \multicolumn{2}{c}{\textbf{Prediction}} \\
        \cmidrule(lr){4-5} \cmidrule(lr){6-7}
        & & \textbf{Method} & SSIM $\Uparrow$ & LPIPS $\Downarrow$ & SSIM $\Uparrow$ & LPIPS $\Downarrow$ \\
        \midrule
        \multirow{4}{*}{%
          \rotatebox[origin=c]{90}{%
            \begin{tabular}{@{}c@{}}
              \scriptsize\textbf{OCRL}\\[-3pt]
              \scriptsize\textbf{OOO-Hard}
            \end{tabular}%
          }%
        }
            & \multirow{2}{*}{\rotatebox[origin=c]{90}{\scriptsize ID}}  & DreamerV3           & $0.628\std{0.003}$ & $0.307\std{0.004}$ & $0.596\std{0.025}$ & $0.357\std{0.023}$ \\
            &                                                             & \OurMethod{} & $\mathbf{0.894}\std{0.006}$ & $\mathbf{0.070}\std{0.002}$ & $\mathbf{0.834}\std{0.020}$ & $\mathbf{0.124}\std{0.013}$ \\
        \cmidrule(lr){2-7}
            & \multirow{2}{*}{\rotatebox[origin=c]{90}{\scriptsize OOD}} & DreamerV3           & $0.686\std{0.004}$ & $0.250\std{0.002}$ & $0.665\std{0.037}$ & $0.280\std{0.021}$ \\
            &                                                             & \OurMethod{} & $\mathbf{0.850}\std{0.006}$ & $\mathbf{0.119}\std{0.003}$ & $\mathbf{0.805}\std{0.025}$ & $\mathbf{0.141}\std{0.017}$ \\
        \midrule
        \multirow{4}{*}{%
          \rotatebox[origin=c]{90}{%
            \begin{tabular}{@{}c@{}}
              \scriptsize\textbf{GA}\\[-3pt]
              \scriptsize\textbf{ShapeColor}
            \end{tabular}%
          }%
        }
            & \multirow{2}{*}{\rotatebox[origin=c]{90}{\scriptsize ID}}  & DreamerV3           & $0.881\std{0.012}$ & $0.178\std{0.015}$ & $0.827\std{0.033}$ & $0.197\std{0.017}$ \\
            &                                                             & \OurMethod{} & $\mathbf{0.941}\std{0.011}$ & $\mathbf{0.092}\std{0.014}$ & $0.822\std{0.030}$ & $\mathbf{0.122}\std{0.013}$ \\
        \cmidrule(lr){2-7}
            & \multirow{2}{*}{\rotatebox[origin=c]{90}{\scriptsize OOD}} & DreamerV3           & $0.859\std{0.010}$ & $0.215\std{0.025}$ & $0.784\std{0.036}$ & $0.242\std{0.018}$ \\
            &                                                             & \OurMethod{} & $\mathbf{0.906}\std{0.011}$ & $\mathbf{0.152}\std{0.020}$ & $\mathbf{0.802}\std{0.035}$ & $\mathbf{0.179}\std{0.016}$ \\
        \bottomrule
    \end{tabular}%
    \caption[Reconstruction and prediction metrics for DreamerV3 and \OurMethod{}]{Reconstruction
    and prediction metrics for DreamerV3 and \OurMethod{}, in distribution (ID) and on held-out
    combinations (OOD). Both world models are trained for 100k steps; predictions run $15$ steps
    ahead. Mean over $3$ seeds and $10$ evaluation episodes, with confidence intervals as
    subscripts.}
    \label{tab:recon_pred}
\end{table}

\section{Additional Analyses}
\label{app:additional}

\subsection{Held-Out Appearance Combinations Test the Encoder as Much as the Format}
\label{app:ood_compgen}

The upper block of Table~\ref{tab:ood_compgen} holds out combinations of two appearance attributes,
which \OurMethod{} represents in a single learned appearance code. We therefore treat these numbers as
system results rather than as direct evidence for the format argument. These splits are a weaker test
of format than the position $\times$ colour splits of Section~\ref{sec:exp_dose} for two reasons.
First, Proposition~\ref{prop:factor} gives no transfer shortcut when the two attributes share a code
(Section~\ref{sec:theory}); the head still has to extrapolate within that appearance vector.
Second, the encoder determines what the head actually receives. In reconstructions of held-out
(shape, colour) pairs, we observed cases with the correct position and shape but a colour borrowed from
a pairing seen in training. A held-out episode can therefore reach the head looking like a seen case,
so its return reflects encoder coverage as well as the format of the emitted code. The position
$\times$ colour splits avoid both issues: the two attributes are encoded by separate mechanisms, and
a held-out cell combines codes that the encoder has already seen.

\subsection{Perception Check and Qualitative Results}
\label{app:recon_pred}

\begin{figure}[tbp]
    \centering
    \begin{subfigure}[t]{0.8\linewidth}
        \centering
        \includegraphics[width=\linewidth]{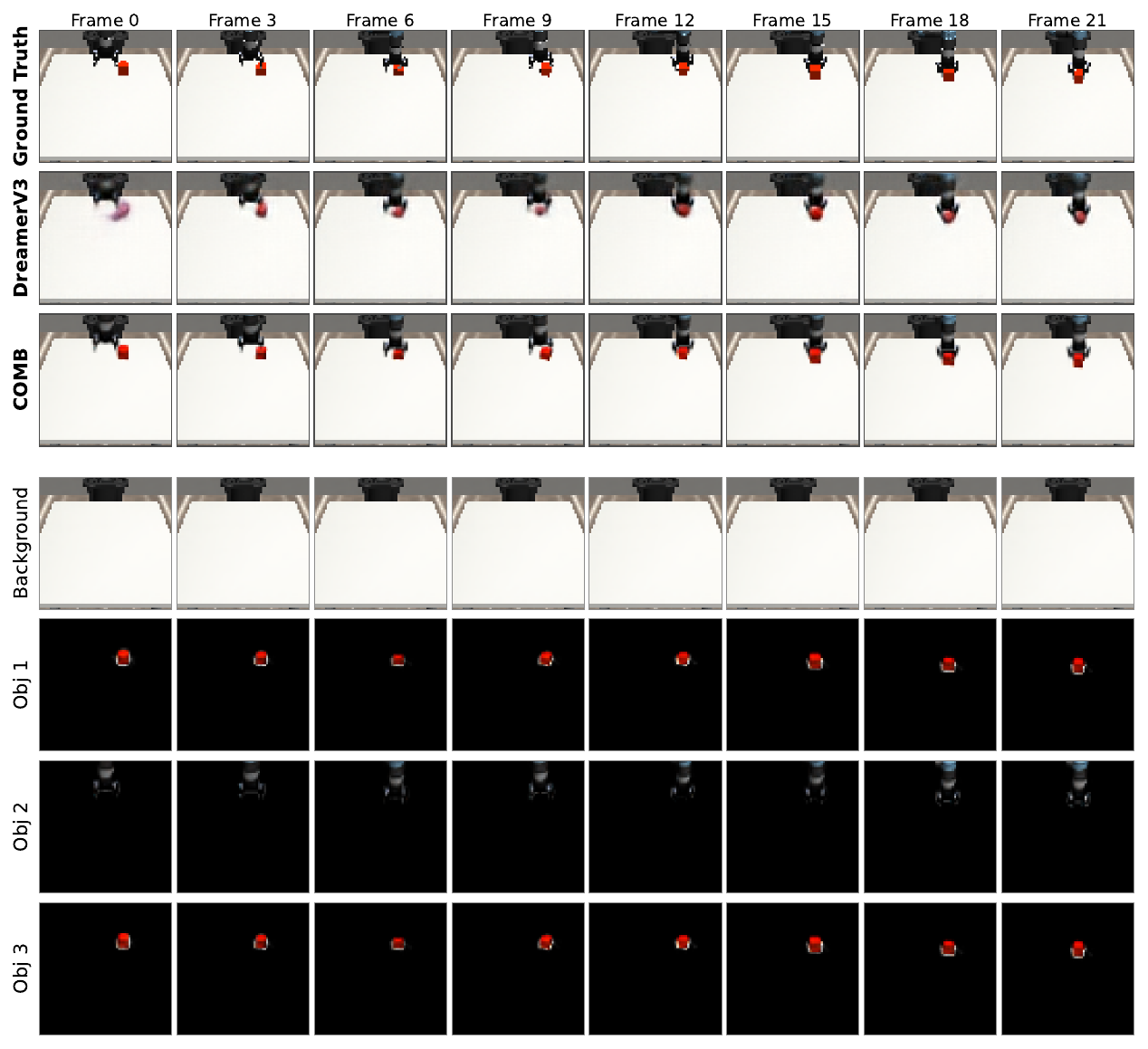}
        \caption{GA-ShapeColor, in distribution.}
        \label{fig:a_rec}
    \end{subfigure}

    \medskip
    \begin{subfigure}[t]{0.8\linewidth}
        \centering
        \includegraphics[width=\linewidth]{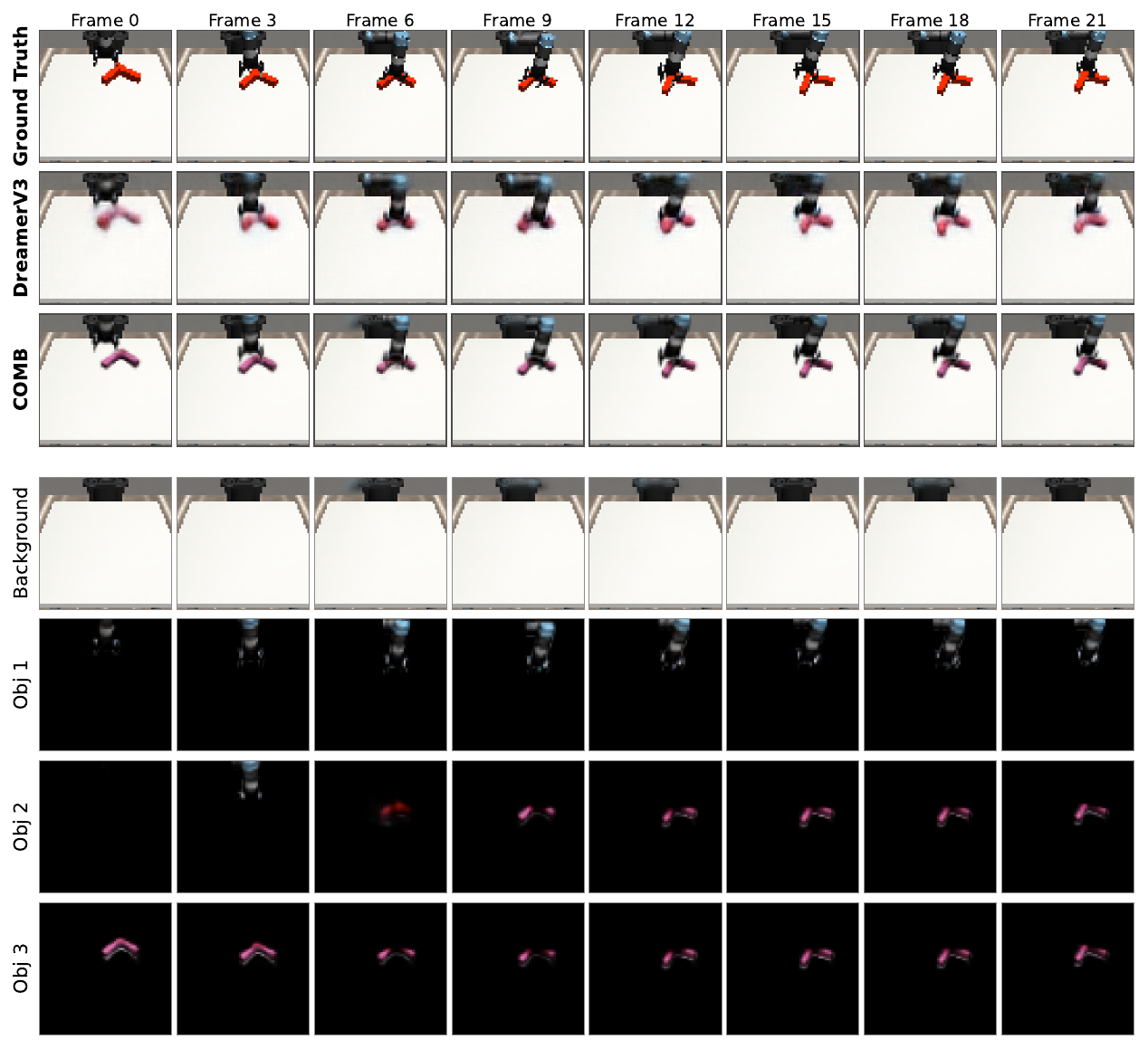}
        \caption{GA-ShapeColor, held-out combination.}
        \label{fig:b_rec}
    \end{subfigure}
    \caption{Reconstructions by DreamerV3 and \OurMethod{}, with \OurMethod{}'s per-particle masks below.}
    \label{fig:reconstructions}
\end{figure}

\begin{figure}[tbp]
    \centering
    \begin{subfigure}[t]{0.8\linewidth}
        \centering
        \includegraphics[width=\linewidth]{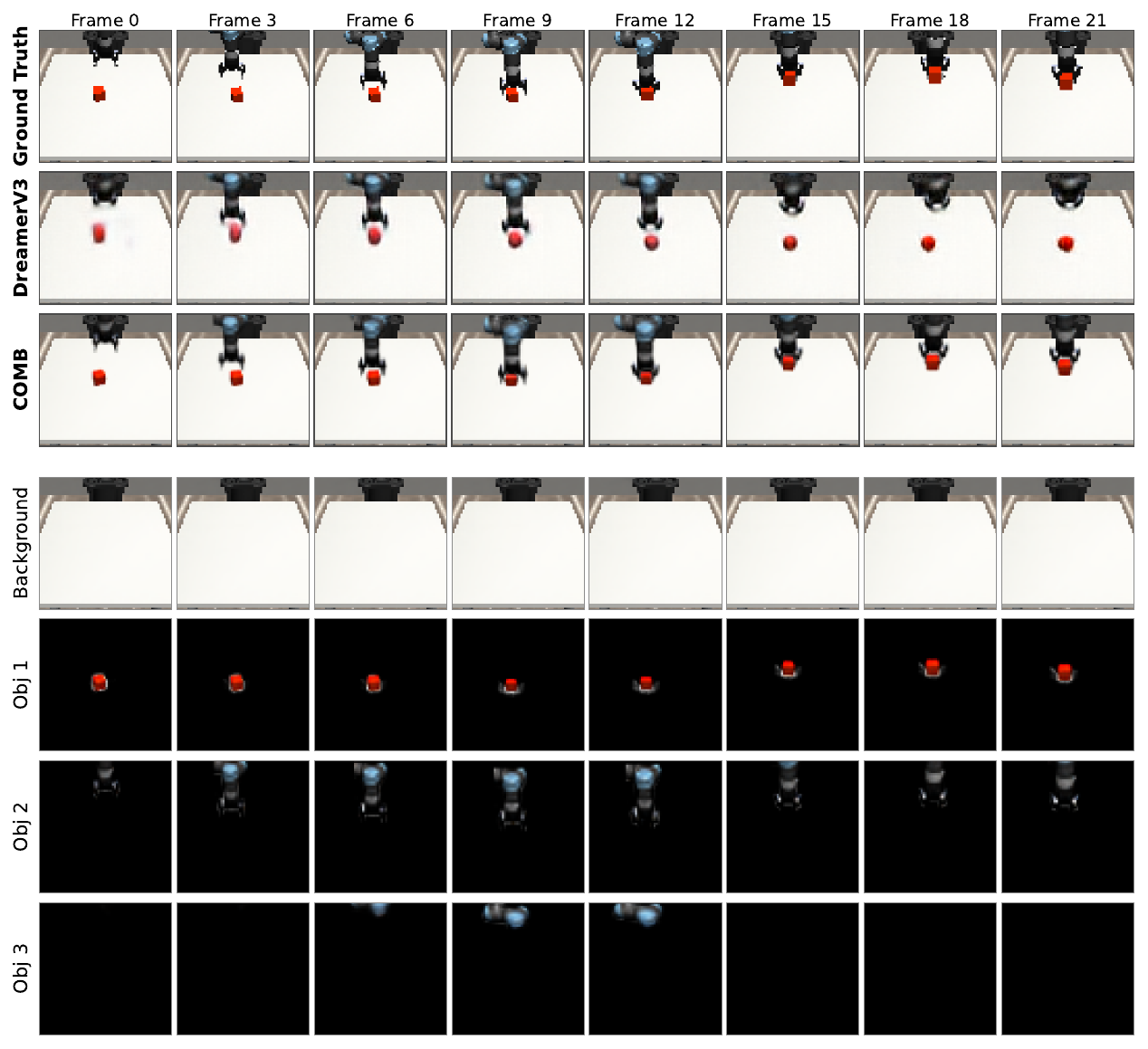}
        \caption{GA-ShapeColor, in distribution.}
        \label{fig:a_pred}
    \end{subfigure}

    \medskip
    \begin{subfigure}[t]{0.8\linewidth}
        \centering
        \includegraphics[width=\linewidth]{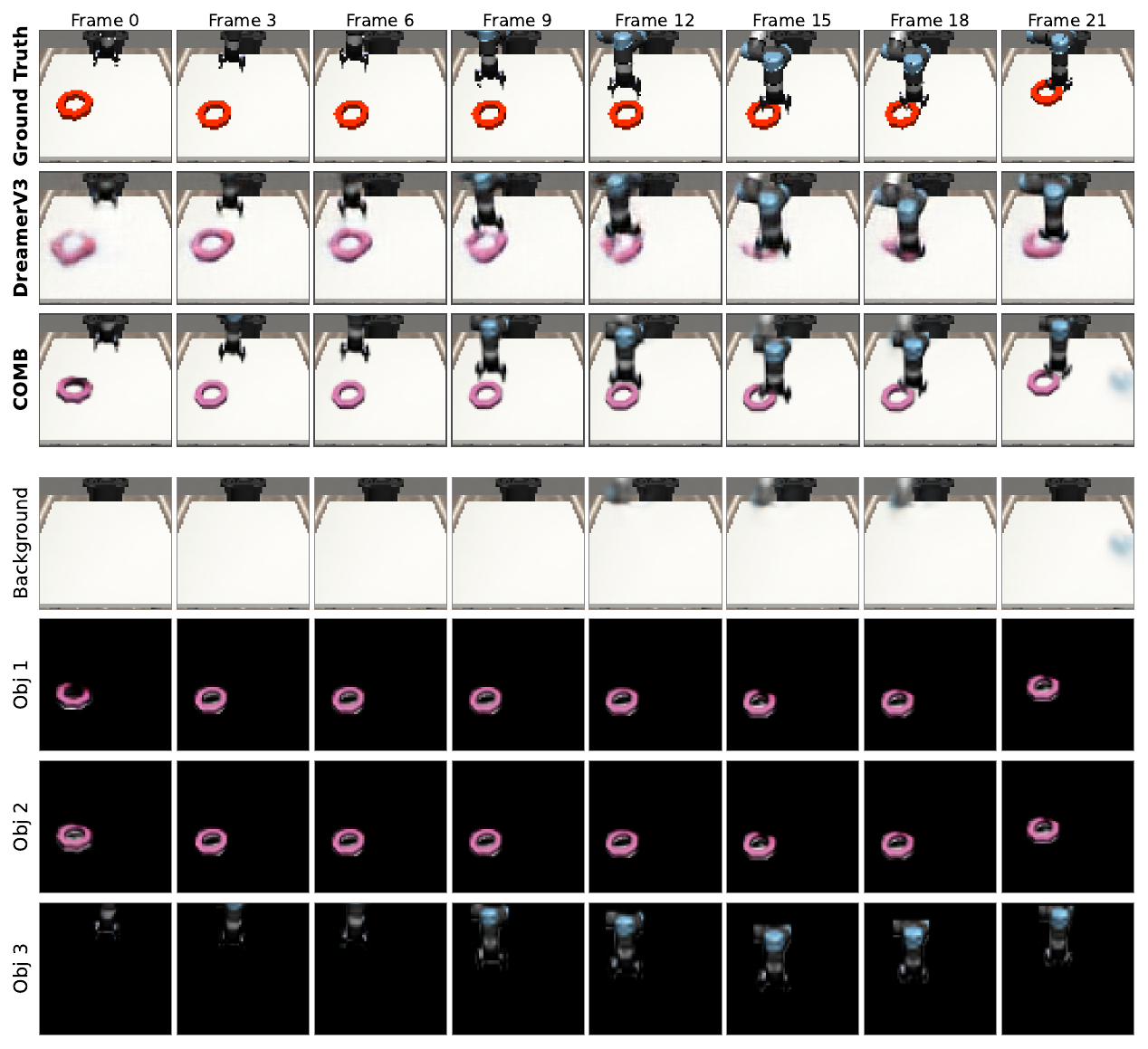}
        \caption{GA-ShapeColor, held-out combination.}
        \label{fig:b_pred}
    \end{subfigure}
    \caption{Multi-step predictions by DreamerV3 and \OurMethod{}, with \OurMethod{}'s per-particle
    masks below.}
    \label{fig:predictions}
\end{figure}

The dose experiments assume that the frozen encoder captures the relevant scene information. On
OCRL-OOO-Hard and GA-ShapeColor, \OurMethod{} has better reconstruction and multi-step prediction
than DreamerV3 both in distribution and on held-out combinations, with one exception: prediction SSIM
for in-distribution GA-ShapeColor is similar ($0.822$ versus $0.827$), although \OurMethod{} still has
lower LPIPS on that cell (Table~\ref{tab:recon_pred}; examples are shown in
Figures~\ref{fig:reconstructions} and~\ref{fig:predictions}). These results support using its latents
for the dial and dose experiments. At the same time, they leave open how much of the policy-learning
gain in Section~\ref{sec:exp_policy_learning} comes from perception versus the representation format.
The dose experiments therefore freeze the encoder to isolate the latter.

\begin{figure}[H]
    \centering
    \includegraphics[width=0.8\linewidth]{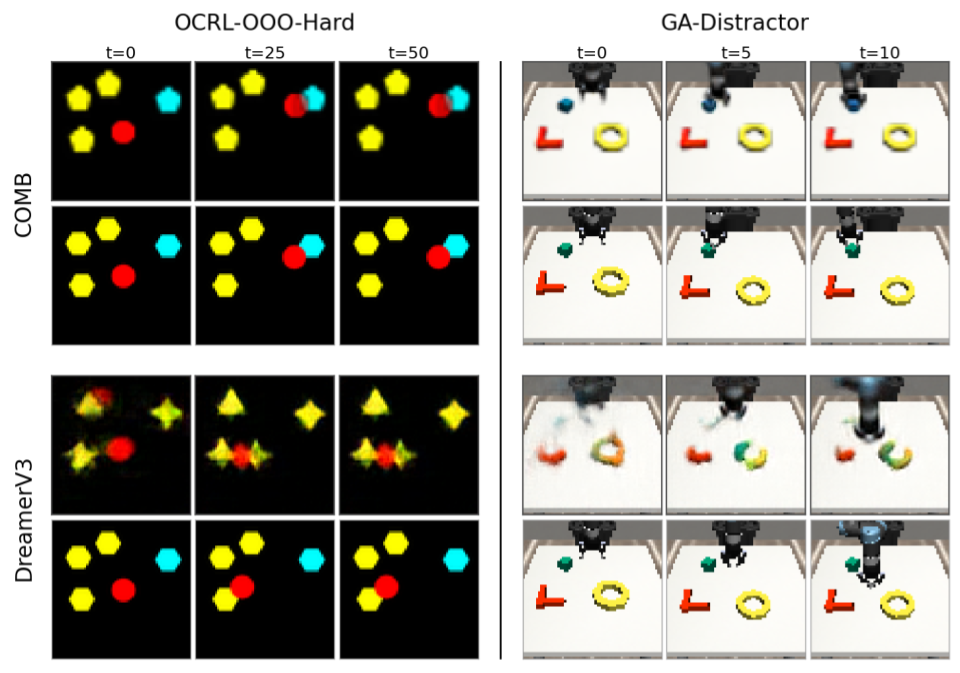}
    \caption[Qualitative rollouts on held-out conditions]{Qualitative rollouts on held-out
        (shape, colour) combinations of \emph{OCRL-OOO-Hard} and an unseen target colour in
        \emph{GA-Distractor}. Each model is initialized from the same state and rolled out
        autoregressively under the
        actions selected by its own learned policy. The second row of each block shows the same
        action sequence executed in the real environment for reference. }
    \label{fig:ood_rollout}
\end{figure}

Figure~\ref{fig:ood_rollout} compares imagined rollouts of the learned policies on held-out
combinations. Each model is rolled out from the same state under the actions of its own policy:
\OurMethod{}'s imagined rollouts keep the objects' positions and motion consistent with the real
environment, while DreamerV3's blur or lose them.

\end{document}